\documentclass{bmvc2k}

\title{Enabling VGGT for Pose-Free Sparse-View 3D Gaussian Splatting}

\addauthor{Mahmoud Chick Zaouali}{mahmoudchickzaouali@uvic.ca}{1}
\addauthor{Todd Charter}{toddch@uvic.ca}{1}
\addauthor{Homayoun Najjaran}{najjaran@uvic.ca}{1}

\addinstitution{
 University of Victoria\\
 Victoria, BC, Canada
}

\runninghead{Chick Zaouali et al.}{VGGT for Pose-Free Sparse-View 3DGS}

\usepackage{amssymb}
\usepackage{amsmath}
\usepackage{multirow}
\usepackage{booktabs}
\usepackage{graphicx}
\usepackage{placeins}

\hypersetup{pdftitle={Enabling VGGT for Pose-Free Sparse-View 3D Gaussian Splatting},pdfauthor={Mahmoud Chick Zaouali; Todd Charter; Homayoun Najjaran}}
\begin{document}

\maketitle
\begin{center}\small Preprint\end{center}

\begin{figure}[!h]
\centering
\setlength{\tabcolsep}{1.5pt}
\renewcommand{\arraystretch}{1.0}
\begin{tabular}{ccc}
\includegraphics[width=0.24\linewidth]{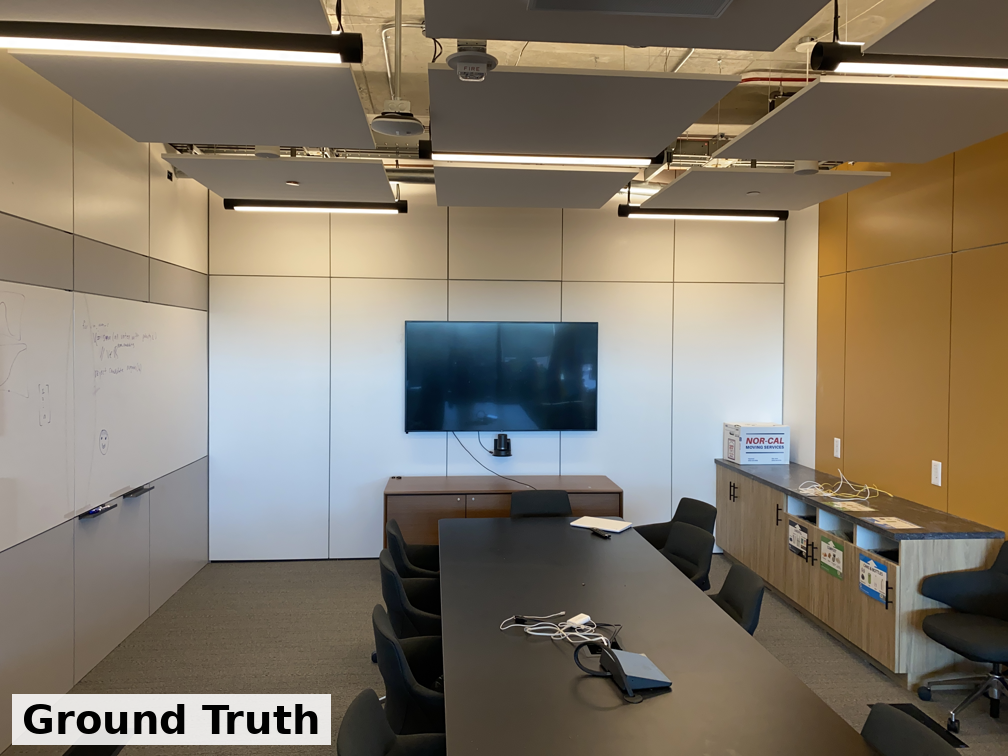}
 & \includegraphics[width=0.24\linewidth]{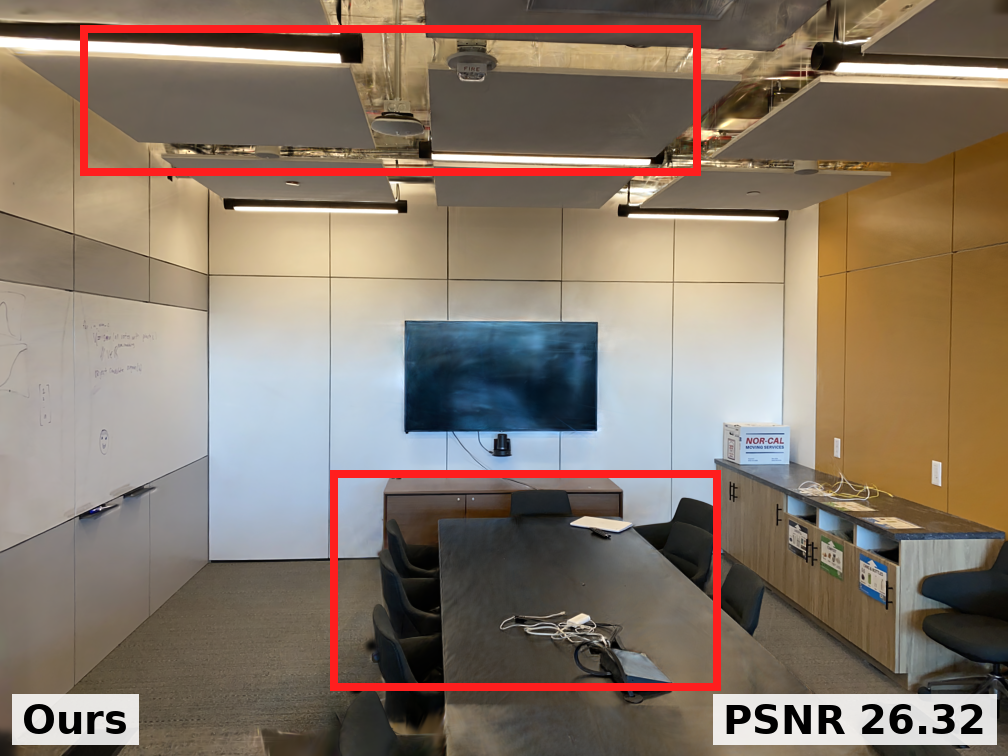}
 & \includegraphics[width=0.24\linewidth]{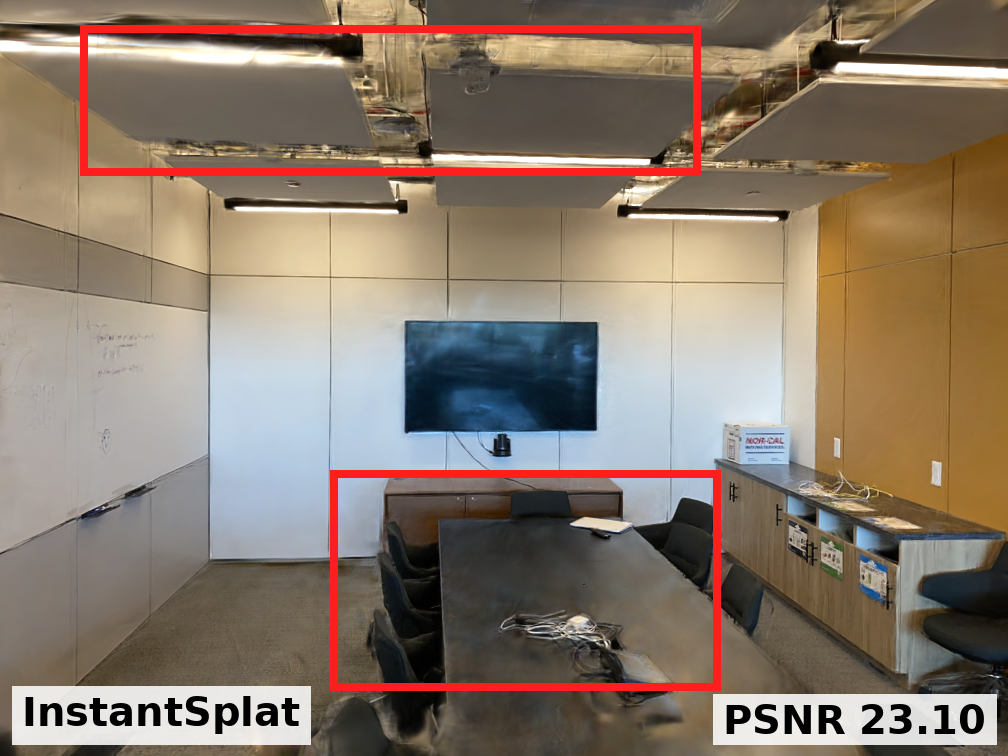} \\
\includegraphics[width=0.24\linewidth]{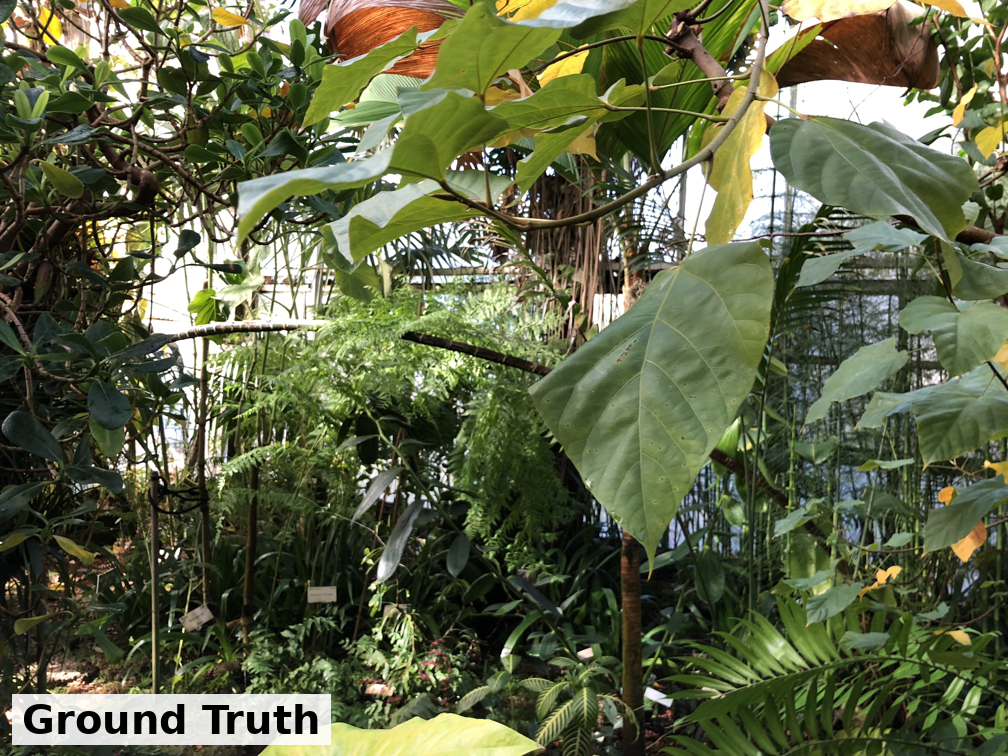}
 & \includegraphics[width=0.24\linewidth]{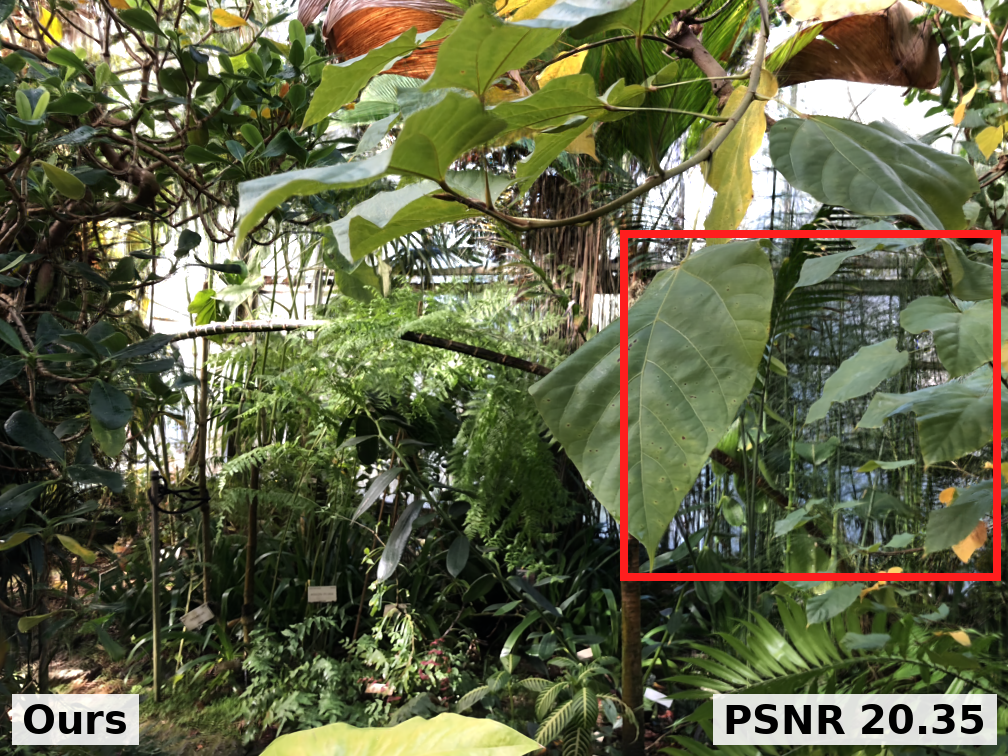}
 & \includegraphics[width=0.24\linewidth]{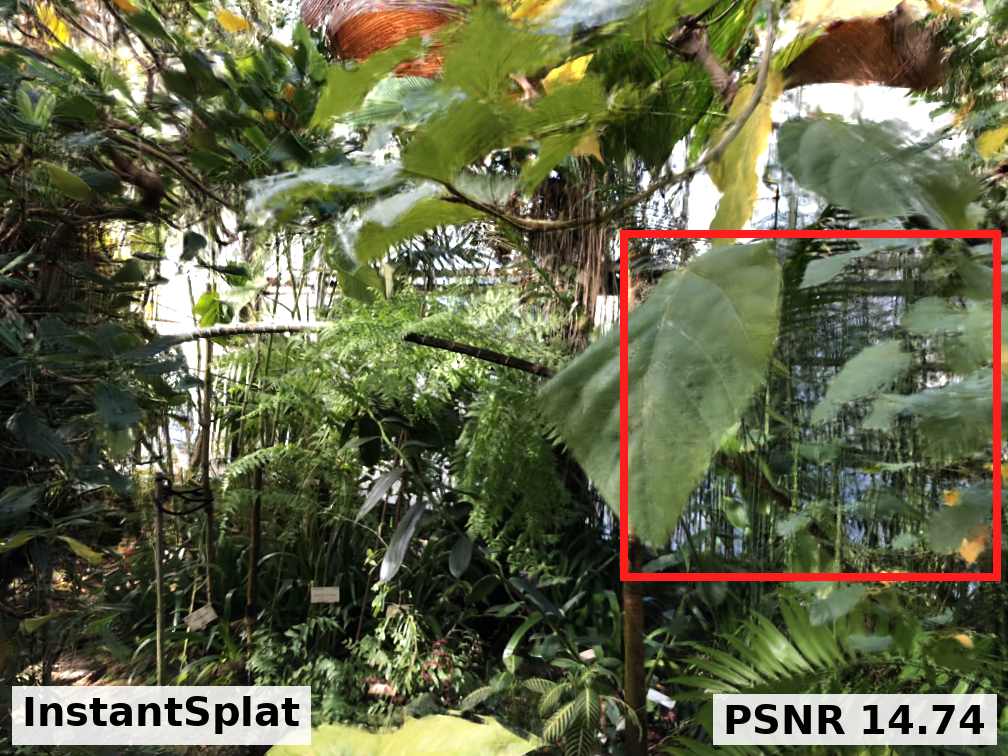} \\
\end{tabular}
\caption{Our pose-free pipeline turns VGGT into a practical
sparse-view 3DGS initializer through two complementary
contributions: a scale-aware near-plane that restores the 3DGS
near-plane culling's scale-equivariance under VGGT's canonical frame, and
the integration of GGPT as our cross-view refinement stage.
Together they yield sharper geometry and more accurate camera
poses than InstantSplat across Tanks \& Temples (T\&T),
MVImgNet, and LLFF.}
\label{fig:teaser}
\end{figure}

\begin{abstract}
Pose-free novel view synthesis from sparse views requires both
accurate camera estimation and a well-initialized scene
representation, yet Structure-from-Motion (SfM) is fragile under
limited correspondences. Besides, 3D Gaussian Splatting (3DGS) is
highly sensitive to its initialization. Recent feed-forward models such as
the Visual Geometry Grounded Transformer (VGGT) jointly predict
cameras and dense geometry from unposed images in a single forward
pass, making them attractive priors for sparse-view 3DGS
initialization. However, directly using VGGT is not straightforward
and yields noticeable degraded rendering quality in the sparse-view
regime. We present a pipeline that unlocks VGGT for this setting
through two complementary contributions. First, we identify a
scale-invariance limitation in the 3DGS rasterizer whose fixed
near-plane culling is incompatible with VGGT's non-metric
predictions, and propose a scale-adaptive near-plane that restores
scale-equivariance of near-plane culling. Second, we adopt the
Geometry-Grounded Point Transformer (GGPT) with RoMa-v2 matches to
address VGGT's residual multi-view inconsistencies, recalibrating
it to prioritize rendering quality over point-cloud accuracy. We
evaluate on Tanks \& Temples (T\&T), MVImgNet, and LLFF at 3, 6,
and 12 input views, and compare rendering quality and pose accuracy against prior
pose-free sparse-view baselines.
\end{abstract}

\section{Introduction}
\label{sec:intro}
Novel view synthesis (NVS) from a small number of images is a
longstanding problem in computer vision, with applications in
AR/VR, robotics, and content creation. Neural scene
representations such as NeRF \cite{mildenhall2021nerf} and 3D
Gaussian Splatting (3DGS) \cite{kerbl20233d} achieve high
fidelity, but most high-quality pipelines rely on accurate camera
poses obtained via Structure-from-Motion (SfM). SfM becomes
unreliable in the sparse-view regime due to limited feature
correspondences, allowing small pose inaccuracies to propagate
through the reconstruction process and degrade both geometry and
rendering quality. This failure mode is most severe under
extreme sparsity (e.g., 2--3 input views).

Geometry foundation models such as DUSt3R \cite{wang2024dust3r}
and MASt3R \cite{leroy2024grounding} sidestep SfM by predicting
dense 3D cues from uncalibrated imagery and have been adopted as
initialization priors in pose-free pipelines like
InstantSplat \cite{fan2024instantsplat}. More recently, the
Visual Geometry Grounded Transformer
(VGGT) \cite{wang2025vggt} extends this paradigm by jointly
predicting per-view cameras and dense geometry in a single
forward pass, making it an attractive candidate prior for
sparse-view pose-free reconstruction. Two limitations stand in
the way of using VGGT directly with 3DGS. First, raw VGGT
predictions exhibit residual multi-view inconsistencies that
grow on out-of-domain captures, a limitation also noted by the
concurrent GGPT \cite{chen2026ggpt}, which introduces a
cross-view refinement stage to address it. Second, VGGT outputs
lie in a canonical, normalized coordinate frame whose scale
differs from the COLMAP-style scale assumed by the 3DGS
rasterizer's hardcoded near-plane, which then culls visible
VGGT-initialized geometry at every rasterization call.

These two observations motivate our contributions. We make the
3DGS rasterizer scale-aware so that its near-plane adapts to the
intrinsic scale of the VGGT-initialized scene, and we attach
GGPT as an explicit cross-view refinement that corrects raw
VGGT's multi-view inconsistencies. A naive application of GGPT
is harmful in the sparse-view regime: its default direct linear
transform (DLT) acceptance thresholds (matching score,
reprojection error, epipolar consistency, and minimum
triangulation angle) were calibrated for the original point-cloud
reconstruction objective and reject a substantial fraction of
candidate points when only 3--12 views are available, starving
the 3DGS optimizer of supervision. We therefore recalibrate these thresholds for the
sparse-view setting, preserving enough scene coverage to drive
3DGS optimization while still rejecting unreliable
triangulations. Our contributions are twofold. First, we
propose a scale-aware adaptation of the 3DGS rasterizer that
accepts VGGT-initialized scenes in their native canonical frame,
removing the dependency on a COLMAP-scale initialization. Second,
we adapt GGPT into a sparse-view 3DGS initializer by
recalibrating its DLT acceptance thresholds and adding a
raw-VGGT fallback for the pixels GGPT would otherwise discard,
together preserving the dense coverage that 3DGS optimization
requires. We evaluate the resulting pipeline on Tanks \& Temples
(T\&T), MVImgNet, and LLFF at 3, 6, and 12 input views
against the InstantSplat baseline, with ablations of each
adaptation.

\section{Related Work}
\label{sec:related}

\subsection{Sparse-View Reconstruction with Gaussian Splatting}
A large body of work addresses novel view synthesis from sparse
inputs. In the posed regime, NeRF-based methods inject
regularization or auxiliary priors to stabilize few-shot
training \cite{niemeyer2022regnerf,deng2022depth,jain2021putting,
yang2023freenerf}, and similar ideas have been extended to 3DGS
through expanded sparse Gaussian sets \cite{zhu2024fsgs} and
depth-prior regularization \cite{xiong2024sparsegs}. A related
direction learns cross-scene priors that avoid per-scene
optimization but still assume calibrated
inputs \cite{yu2021pixelnerf,wang2021ibrnet,chen2024mvsplat,
min2024epipolar}. All of these methods degrade when calibration is
inaccurate, which is the common failure mode under extreme
sparsity. The pose-free setting addresses this by jointly
reasoning about cameras and structure.
InstantSplat \cite{fan2024instantsplat} initializes geometry and
poses from MASt3R \cite{leroy2024grounding} and jointly refines
them via Gaussian bundle adjustment;
FreeSplatter \cite{xu2025freesplatter} predicts Gaussians directly
from uncalibrated inputs; Splatt3R \cite{smart2024splatt3r}
extends MASt3R to stereo Gaussian prediction; and Gaussian
Scenes \cite{paul2024gaussian} incorporates diffusion priors to
suppress artifacts under sparse pose-free inputs.
NoPoSplat \cite{ye2025no} predicts Gaussians in one input view's
canonical frame under ground-truth pose supervision, and
SPFSplat \cite{huang2025no} removes that supervision through a
self-supervised rendering and reprojection loss.
Our work sits in this pose-free regime but differs from
MASt3R-initialized pipelines by combining an N-view feed-forward
predictor (VGGT) with a GGPT-style geometric refinement stage
and a scale-aware 3DGS rasterizer compatible with
VGGT's canonical coordinate frame.

\subsection{Geometry Foundation Models and Cross-View Refinement}
Geometry foundation models predict dense 3D cues directly from
uncalibrated imagery. DUSt3R \cite{wang2024dust3r} casts pairwise
reconstruction as pointmap regression and fuses predictions through
global alignment, while MASt3R \cite{leroy2024grounding} adds dense
local features for accurate correspondence estimation.
VGGT \cite{wang2025vggt} extends this direction to arbitrary
numbers of views, jointly predicting cameras and dense geometry
in a single feed-forward pass, but its canonical outputs can
remain imperfectly consistent across
views \cite{chen2026ggpt,liu2025vggt}.
Recent work refines these predictions with additional geometric
alignment. VGGT-X \cite{liu2025vggt} targets dense captures by
scaling VGGT to large image sets and applying epipolar global
alignment, whereas GGPT \cite{chen2026ggpt} targets sparse
inputs by combining dense
matching \cite{edstedt2024roma,edstedt2025roma,zhang2025ufm},
sparse bundle adjustment, DLT triangulation, and
point-transformer residual correction \cite{wu2024point}. GGPT,
however, is designed for point-cloud reconstruction rather than
sparse-view 3DGS initialization.
GeSplat \cite{lu2025gesplat} instead modifies the 3DGS
formulation with a hybrid Gaussian representation, graph-guided
refinement, and flow-based depth regularization.
Our work uses GGPT as a cross-view refinement stage before
standard 3DGS optimization. We adapt it to sparse-view
novel-view synthesis by recalibrating its triangulation
thresholds, adding a VGGT fallback for coverage, and introducing
a scale-aware rasterizer that accepts VGGT's canonical-frame
geometry directly.

\section{Methodology}
\label{sec:method}

\begin{figure*}[t]
\centering
\includegraphics[width=\linewidth]{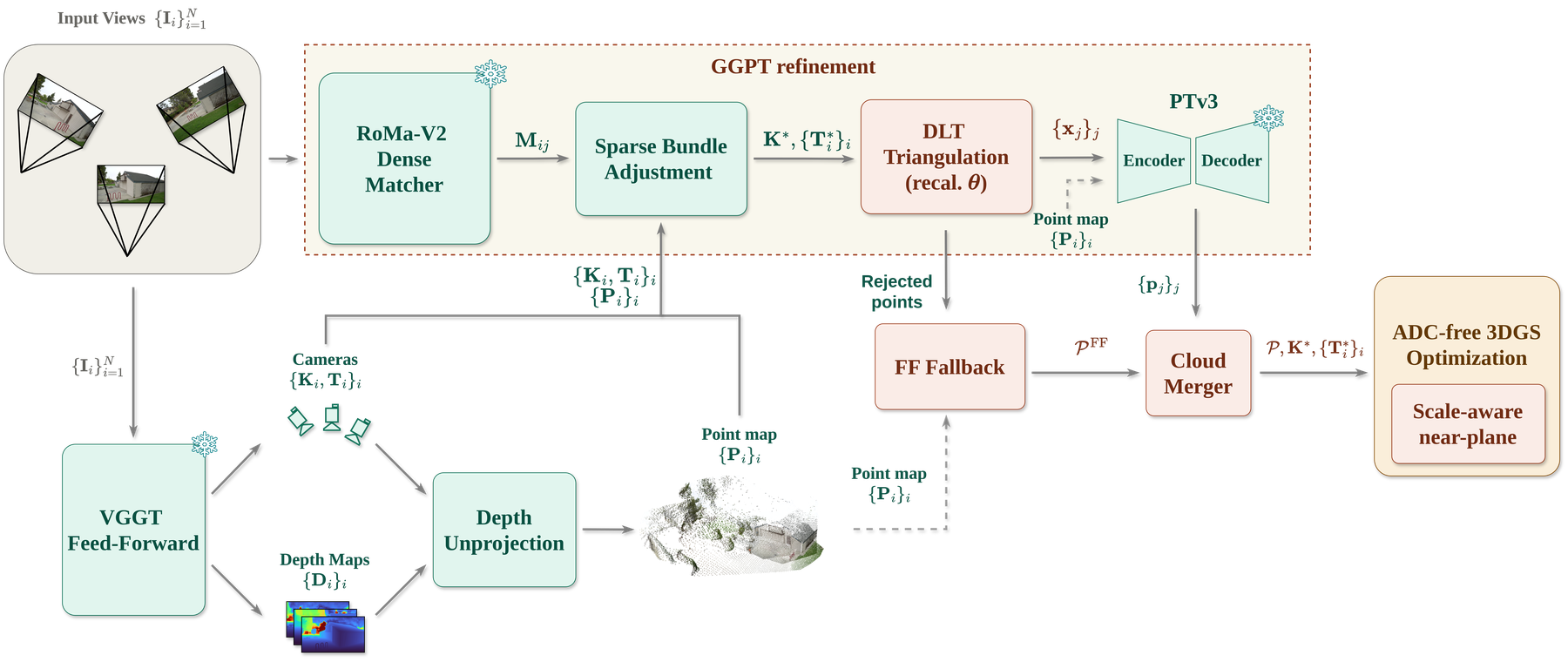}
\caption{\textbf{Overall pipeline.} Given $N$ unposed images,
VGGT predicts per-view cameras
$\{\mathbf{K}_i,\mathbf{T}_i\}_i$ and depth maps
$\{\mathbf{D}_i\}_i$, which are unprojected into point maps
$\{\mathbf{P}_i\}_i$. GGPT refines this initialization using
RoMa-V2 matches $\mathbf{M}_{ij}$, sparse bundle adjustment
$(\mathbf{K}^*,\{\mathbf{T}_i^*\}_i)$, DLT triangulation, and
PTv3 residual correction to produce refined points
$\{\mathbf{p}_j\}_j$. Pixels not verified by DLT are filled with
raw VGGT fallback points $\mathcal{P}^{\mathrm{FF}}$, yielding
the final cloud
$\mathcal{P}=\{\mathbf{p}_j\}_j\cup\mathcal{P}^{\mathrm{FF}}$.
The merged cloud and refined cameras initialize 3DGS optimization
with a scale-aware near plane. Snowflakes denote pretrained
modules; pink boxes denote our task-specific additions.}
\label{fig:pipeline}
\end{figure*}

Given $N$ unposed input images $\{\mathbf{I}_i\}_{i=1}^{N}$ with
$N\in\{3,6,12\}$, we recover per-view camera parameters and a
3DGS  scene that
supports photorealistic sparse-view novel-view rendering, without any
SfM preprocessing. The pipeline proceeds in
three stages, illustrated in Figure \ref{fig:pipeline}: a single
forward pass of VGGT provides initial cameras and dense geometry
in a canonical coordinate frame
(Section \ref{sec:method-vggt}); GGPT refines
this output into a multi-view-consistent point cloud and
shared-camera intrinsics through dense matching, sparse bundle
adjustment, and a 3D point transformer
(Section \ref{sec:method-ggpt}); and the refined
initialization drives joint pose and Gaussian optimization following
InstantSplat, using a scale-aware rasterizer that adapts the near plane
to the scene scale (Section~\ref{sec:method-nearplane}).

\subsection{VGGT Feed-Forward Initialization}
\label{sec:method-vggt}
We follow VGGT's standard preprocessing and resize the input images to
the network resolution $H_{\mathrm{net}}\times W_{\mathrm{net}}$. A
single forward pass predicts, for each view $i$, a world-to-camera pose
$\mathbf{T}_i\in\mathbb{R}^{3\times4}$, an intrinsic
matrix $\mathbf{K}_i\in\mathbb{R}^{3\times3}$, a dense depth map
$\mathbf{D}_i\in\mathbb{R}^{H_{\mathrm{net}}\times W_{\mathrm{net}}}$,
and a confidence map
$\mathbf{C}_i\in\mathbb{R}^{H_{\mathrm{net}}\times W_{\mathrm{net}}}$.
These quantities are expressed in VGGT's canonical coordinate frame,
whose global scale is not necessarily compatible with the
fixed near plane used by the downstream 3DGS rasterizer.

VGGT predicts a full pinhole calibration for each view, with independent
$f_{x,i}$ and $f_{y,i}$. We pass the per-view intrinsics to GGPT
unchanged; its bundle-adjustment stage subsequently enforces the shared
simple-pinhole model used by the downstream optimizer. For each view, we
unproject $\mathbf{D}_i$ with $\mathbf{K}_i$ and $\mathbf{T}_i$
to obtain a world-space point map
$\mathbf{P}_i\in\mathbb{R}^{H_{\mathrm{net}}\times W_{\mathrm{net}}\times3}$;
the resulting collection $\{\mathbf{P}_i\}_i$ provides the dense
geometric input to GGPT. When exporting cameras
at the original image resolution, we scale the focal lengths and
principal point by
$s_x=W_{\mathrm{orig}}/W_{\mathrm{net}}$ and
$s_y=H_{\mathrm{orig}}/H_{\mathrm{net}}$ along the two image axes.

\subsection{GGPT Cross-View Refinement}
\label{sec:method-ggpt}
GGPT refines the VGGT prediction in two stages. First, a dense feature
matcher \cite{edstedt2024roma,edstedt2025roma,zhang2025ufm}
produces, for each view pair $(i,j)$, a dense correspondence
field $\mathbf{M}_{ij}$ with associated match scores. GGPT
filters $\mathbf{M}_{ij}$ by a cycle-consistency check, retaining
only matches that round-trip across the view pair within
tolerance. The surviving correspondences are used in a sparse
bundle adjustment initialized by VGGT's cameras and per-view
point maps, producing refined intrinsic $\mathbf{K}^*$ and
extrinsics $\{\mathbf{T}_i^*\}_i$. The refined cameras then
triangulate candidate 3D points using multi-view direct linear
transform (DLT). A candidate is accepted only if it passes four
geometric checks: matching score, reprojection error, epipolar
error, and triangulation angle. We denote their thresholds by
\begin{equation}
  \boldsymbol{\theta} = (\theta_s,\theta_r,\theta_e,\theta_\alpha).
  \label{eq:ggpt-thresholds}
\end{equation}
Second, a 3D point transformer (PTv3) \cite{wu2024point} refines
the dense point map $\{\mathbf{P}_i\}_i$ under the geometric
guidance of the DLT-accepted points $\{\mathbf{x}_j\}_j$,
predicting a per-point residual $\delta_j$ and producing refined
points $\mathbf{p}_j=\mathbf{x}_j+\delta_j$. Following GGPT, PTv3
operates on local patches, so not every dense pixel is refined.

GGPT is itself designed for sparse-view point-cloud reconstruction.
However, its default triangulation thresholds are tuned for the
original reconstruction objective rather than downstream 3DGS
initialization. When used to initialize Gaussians from
only $N\in\{3,6,12\}$ input views, we observed that the default
filtering can still produce overly sparse coverage in low-texture
or weak-baseline regions. We therefore retain GGPT's sparse-view
reconstruction pipeline and geometric verification strategy, but
slightly re-parameterize the acceptance thresholds
$\boldsymbol{\theta}$ to improve point coverage for 3DGS
optimization. The specific threshold values are reported in
Section \ref{sec:exp-impl}.

At $3$ views, GGPT discards a substantial fraction of candidate
points, namely those neither DLT-verified nor PTv3-refined. We
fill these gaps with the corresponding raw VGGT points from
$\{\mathbf{P}_i\}_i$, defining the feed-forward (FF) fallback set
$\mathcal{P}^{\text{FF}}$. The final cloud combines the refined
and fallback points:
\begin{equation}
  \mathcal{P} = \{\mathbf{p}_j\}_j \cup \mathcal{P}^{\text{FF}}.
  \label{eq:refined-cloud}
\end{equation}
This preserves dense coverage for the downstream 3DGS
optimization without modifying the DLT-verified or PTv3-refined
points.
The output of this stage is the refined cloud $\mathcal{P}$,
refined extrinsics $\{\mathbf{T}_i^*\}_i$, and the shared
refined intrinsic $\mathbf{K}^*$.

\subsection{Scale-Aware Near Plane for the 3DGS Rasterizer}
\label{sec:method-nearplane}

The 3DGS rasterizer culls any Gaussian center
$\mathbf{p}_j\in\mathcal{P}$ whose camera-space depth from view $i$,
$z_{ij}=(\mathbf{T}_i\mathbf{p}_j)_z$, falls below
a fixed threshold $z_{\mathrm{near}}=0.2$ \cite{kerbl20233d}:
\begin{equation}
  z_{ij} \le z_{\mathrm{near}}
  \;\Longrightarrow\;
  \mathbf{p}_j \text{ is culled from view } i.
  \label{eq:cull}
\end{equation}
Pose-free reconstruction is defined only up to a global
similarity \cite{wang2025vggt}, so the cull condition must be
invariant under any uniform rescaling of the world. The hardcoded
threshold violates this: under a rescaling by $k>0$,
$z_{ij}\mapsto kz_{ij}$ while $z_{\mathrm{near}}$ stays fixed, so
the cull set in Eq. \eqref{eq:cull} depends on $k$. The failure is
acute for VGGT, whose canonical frame normalizes predictions to
unit average Euclidean distance from the
origin; valid foreground centers lie near or
below $0.2$ and are removed for scale rather than visibility
reasons.

\begin{figure}[t]
\centering
\includegraphics[width=0.72\linewidth]{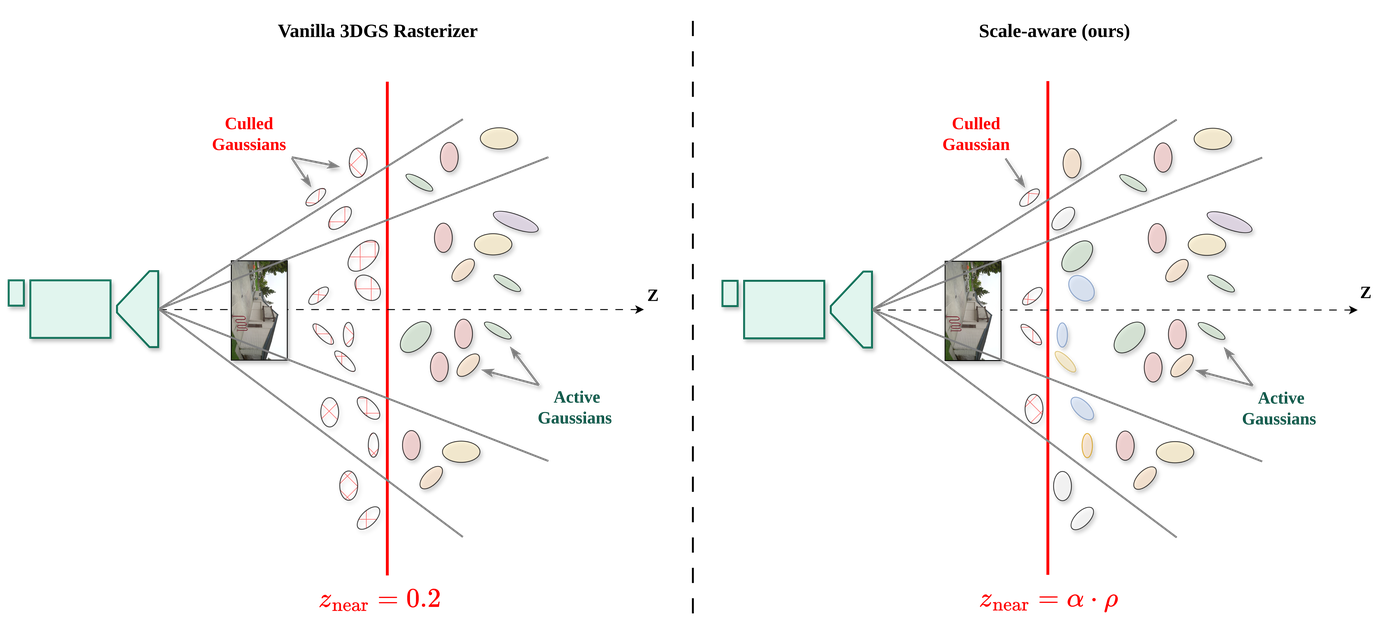}
\caption{\textbf{Scale-aware near-plane vs.\ vanilla 3DGS.} Side
view of a camera frustum, optical axis along $z$. In the
\emph{left panel}, the vanilla rasterizer uses a fixed
$z_{\mathrm{near}}=0.2$, which under VGGT's canonical scale sits
inside the foreground and culls Gaussian centers with
$z_{ij}\le 0.2$. In the \emph{right panel}, our scale-aware rule
sets $z_{\mathrm{near}}=\alpha\,\rho$ with $\rho$ the median
scene depth and $\alpha\approx 0.058$, so the cull plane scales
with the world. Foreground Gaussians are retained and only
points strictly between the camera and a small fraction of
$\rho$ are removed.}
\label{fig:nearplane}
\end{figure}

We restore invariance by tying $z_{\mathrm{near}}$ to a
degree-$1$-homogeneous estimator of the scene scale. For each
training view, let $\bar d_i = \operatorname{median}\{z_{ij}:
\mathbf{p}_j\in\mathcal{P},\, z_{ij}>0\}$ be the median positive
depth, and set
\begin{equation}
  \rho \;=\; \operatorname{median}_{i=1}^{N} \bar d_i,
  \qquad
  z_{\mathrm{near}} \;=\; \alpha\,\rho.
  \label{eq:scene-scale}
\end{equation}
Both medians scale linearly with the world: under rescaling by
$k$, $\bar d_i\mapsto k\bar d_i$, $\rho\mapsto k\rho$, and the
cull condition $z_{ij}\le\alpha\rho$ becomes
$kz_{ij}\le\alpha k\rho$, leaving the cull set unchanged. The
dimensionless coefficient $\alpha$ is itself invariant under
rescaling; we fix it once by requiring the adaptive threshold to
reproduce the original behavior on a COLMAP-scale reference
reconstruction with scene scale $\rho_{\mathrm{ref}}$,
\begin{equation}
  \alpha \;=\; \frac{0.2}{\rho_{\mathrm{ref}}},
  \label{eq:alpha-calibration}
\end{equation}
yielding $\alpha\approx 0.058$ in our setup. The same value is
used unchanged across all scenes, datasets, and view counts,
without tuning on validation or test rendering metrics.
Figure \ref{fig:nearplane} illustrates the effect of this
substitution on the cull set. Our adaptation preserves the
similarity-scale symmetry directly inside the rasterizer, adds
no optimization stage, and remains orthogonal to the cross-view
consistency role of GGPT.

\paragraph{Concurrent work.}
Meng et al.~\cite{meng2026rethinking} independently identify
near-plane clipping in VGGT-$\Omega$-initialized~\cite{Wang_2026_CVPR}
3DGS and adopt scene-scale-dependent thresholds during training and
evaluation. Their training threshold is based on scene extent, while
their evaluation threshold is derived from inter-camera distances. In
contrast, our formulation uses a unified, robust camera-space depth
statistic for both stages and explicitly establishes the scale
equivariance of the near-plane culling condition under arbitrary
positive global rescaling.

\section{Experiments}
\label{sec:exp}
We evaluate the proposed pipeline on standard sparse-view, pose-free
novel-view-synthesis benchmarks, reporting both rendering quality and
pose accuracy and isolating the contribution of each adaptation
introduced in Section \ref{sec:method}.

\subsection{Datasets and Sparse-View Protocol}
\label{sec:exp-data}

We evaluate on MVImgNet \cite{yu2023mvimgnet},
LLFF \cite{mildenhall2019local}, and
T\&T \cite{knapitsch2017tanks}, covering object-centric captures,
forward-facing handheld scenes, and large-scale indoor and outdoor
scenes. We use the same eight T\&T scenes
and seven MVImgNet scenes as InstantSplat, together with the
standard eight LLFF scenes.

We follow the sparse-view protocol of InstantSplat.
For each scene, $12$ uniformly sampled frames, excluding the first and
last, are held out for evaluation. Training views are sampled uniformly
from the remaining frames with $N\in\{3,6,12\}$. Only the selected
$N$ images are used for reconstruction and optimization; the held-out
views are used exclusively for rendering metrics.

\subsection{Baselines}
\label{sec:exp-baselines}
We compare against the baseline suite reported in
InstantSplat \cite{fan2024instantsplat}, covering COLMAP-initialized
3DGS variants \cite{kerbl20233d,zhu2024fsgs}, COLMAP-free 3DGS
methods \cite{fu2024colmap,fan2024instantsplat}, and pose-free NeRF
methods \cite{bian2023nope,wang2021nerf}. The MASt3R-initialized
InstantSplat is our primary baseline and is re-run locally;
numbers for the remaining baselines are taken
from \cite{fan2024instantsplat}. We run three independent seeds
of our pipeline and of the InstantSplat baseline and report
per-cell means; the per-seed spread is small across all metrics
(median range below $0.25$ dB on PSNR and $0.003$ on LPIPS).
Feed-forward pose-free 3DGS methods are discussed in
Section \ref{sec:related}, but excluded from the main table
because we follow the InstantSplat per-scene optimization
protocol.

\subsection{Implementation Details}
\label{sec:exp-impl}
Our pipeline is implemented in PyTorch and runs on a single
NVIDIA RTX 3090 (24\,GB). We use the pretrained
VGGT model at input resolution
$294{\times}518$ for T\&T and MVImgNet, and
$392{\times}518$ for LLFF; predicted intrinsics are rescaled per
axis to the original image resolution while the estimated
poses are kept unchanged. The GGPT cross-view refinement uses the
RoMaV2 \cite{edstedt2025roma} dense matcher in its base
configuration and the pretrained GGPT point
transformer; our recalibrated DLT thresholds are listed in
Table \ref{tab:dlt-thresholds}. Bundle adjustment uses a
simple-pinhole model with a single shared focal across training
views; in the no-GGPT ablation
(Table \ref{tab:ablation-ggpt}), we collapse
VGGT's per-view focals to their median so that all methods share
the same camera model.
The scale-aware rasterizer
(Section \ref{sec:method-nearplane}) uses $\alpha=0.0578$, held
fixed across all experiments.

Following the training recipe of
InstantSplat \cite{fan2024instantsplat}, with their
confidence-aware per-point optimizer disabled, we optimize each
scene for $1{,}000$ iterations at native image resolution on
T\&T and MVImgNet, and at quarter-resolution for LLFF.

\begin{table}[t]
\centering
\small
\setlength{\tabcolsep}{4pt}
\renewcommand{\arraystretch}{1.0}
\begin{tabular}{lcc}
\hline
DLT check & GGPT default & Ours \\
\hline
$\theta_s$ (score)                       & 0.10 & 0.05 \\
$\theta_r$ (reproj.\ error, px)          & 4.00 & 6.00 \\
$\theta_e$ (epipolar error, px)          & 4.00 & 4.00 \\
$\theta_\alpha$ (tri.\ angle, \textdegree) & 3.00 & 1.00 \\
\hline
\end{tabular}
\caption{Sparse-view recalibration of the four DLT acceptance
thresholds $\boldsymbol{\theta}$ used by GGPT's triangulation
stage (Section \ref{sec:method-ggpt}). The defaults were calibrated
for the original point-cloud reconstruction objective; our values
widen acceptance to
preserve scene coverage while retaining all four geometric reliability
checks.}
\label{tab:dlt-thresholds}
\end{table}

\subsection{Quantitative Results}
\label{sec:exp-quant}
We report rendering quality using PSNR$\uparrow$, SSIM$\uparrow$,
and LPIPS$\downarrow$ (Table \ref{tab:sparse_all}) and camera-pose
accuracy using RPE$_t\downarrow$, RPE$_r\downarrow$, and
ATE$\downarrow$ (Table \ref{tab:pose_all}) on the $3$, $6$, and
$12$-view settings.

\begin{table*}[t]
\centering
\caption{\textbf{Sparse-view novel-view synthesis results across
datasets.} We report training time and reconstruction quality for $3$,
$6$, and $12$ input views using PSNR$\uparrow$, SSIM$\uparrow$, and
LPIPS$\downarrow$. Rows marked with $\dagger$ are reported directly
from \cite{fan2024instantsplat} and were not re-run. InstantSplat and
our pipeline are evaluated under identical splits with $1{,}000$
optimization iterations. Bold values indicate the best results.}
\label{tab:sparse_all}
\resizebox{0.98\textwidth}{!}{
\begin{tabular}{l|c|ccc|ccc|ccc|ccc}
\hline
\textbf{Dataset} & \textbf{Method}
& \multicolumn{3}{c|}{Training Time$\downarrow$}
& \multicolumn{3}{c|}{PSNR$\uparrow$}
& \multicolumn{3}{c|}{LPIPS$\downarrow$}
& \multicolumn{3}{c}{SSIM$\uparrow$} \\
& & 3-view & 6-view & 12-view & 3-view & 6-view & 12-view
& 3-view & 6-view & 12-view & 3-view & 6-view & 12-view \\
\hline
\multirow{5}{*}{\textbf{T\&T}}
& NoPe-NeRF$^\dagger$
& 33min & 47min & 84min
& -- & -- & --
& 0.617 & 0.578 & 0.507
& 0.457 & 0.507 & 0.610 \\
& CF-3DGS$^\dagger$
& 1m06s & 14m40s & 3m30s
& -- & -- & --
& 0.452 & 0.422 & 0.419
& 0.407 & 0.469 & 0.508 \\
& NeRF-mm$^\dagger$
& 7m42s & 14m40s & 29m42s
& -- & -- & --
& 0.642 & 0.625 & 0.602
& 0.402 & 0.431 & 0.468 \\
& InstantSplat
& 24s & \textbf{33s} & \textbf{50s}
& 22.60 & 25.91 & 28.03
& 0.166 & 0.123 & 0.111
& 0.765 & 0.844 & 0.879 \\
& \textbf{Ours}
& \textbf{23s} & 34s & 56s
& \textbf{22.63} & \textbf{26.45} & \textbf{28.87}
& \textbf{0.165} & \textbf{0.111} & \textbf{0.087}
& \textbf{0.771} & \textbf{0.860} & \textbf{0.903} \\
\hline
\multirow{5}{*}{\textbf{MVImgNet}}
& NoPe-NeRF$^\dagger$
& 37min & 53min & 95min
& -- & -- & --
& 0.667 & 0.661 & 0.626
& 0.433 & 0.433 & 0.469 \\
& CF-3DGS$^\dagger$
& 3m35s & 7m29s & 10m36s
& -- & -- & --
& 0.552 & 0.433 & 0.449
& 0.341 & 0.354 & 0.366 \\
& NeRF-mm$^\dagger$
& 8m35s & 16m30s & 33m14s
& -- & -- & --
& 0.700 & 0.625 & 0.602
& 0.375 & 0.369 & 0.372 \\
& InstantSplat
& 38s & \textbf{49s} & \textbf{1m08s}
& 18.09 & 21.44 & 23.42
& 0.378 & 0.283 & 0.262
& 0.552 & 0.671 & 0.717 \\
& \textbf{Ours}
& \textbf{37s} & 52s & 1m22s
& \textbf{18.45} & \textbf{22.45} & \textbf{25.27}
& \textbf{0.355} & \textbf{0.243} & \textbf{0.191}
& \textbf{0.579} & \textbf{0.727} & \textbf{0.814} \\
\hline
\multirow{2}{*}{\textbf{LLFF}}
& InstantSplat
& \textbf{29s} & \textbf{39s} & \textbf{57s}
& 17.79 & 20.58 & 22.19
& 0.314 & 0.249 & 0.234
& 0.580 & 0.673 & 0.718 \\
& \textbf{Ours}
& 31s & 47s & 1m17s
& \textbf{18.18} & \textbf{21.25} & \textbf{22.87}
& \textbf{0.272} & \textbf{0.189} & \textbf{0.156}
& \textbf{0.624} & \textbf{0.735} & \textbf{0.794} \\
\hline
\end{tabular}}
\end{table*}

Table \ref{tab:sparse_all} shows that our VGGT-based pipeline
matches or outperforms InstantSplat on every dataset and view
count, at comparable training
times of tens of seconds. The gap widens with more views on
T\&T and MVImgNet, reflecting the complementary roles of our two
adaptations: the scale-aware near-plane
(Section \ref{sec:method-nearplane}) is most effective on
close-range T\&T captures where VGGT places foreground geometry
inside the rasterizer's default near-plane, while the GGPT
cross-view refinement
(Section \ref{sec:method-ggpt}) is most effective on the
object-centric MVImgNet orbits where MASt3R's pairwise depths
drift in scale and rotation. LLFF is the hardest regime for both
feed-forward predictors because of its narrow parallax, yet our
pipeline retains a consistent margin in PSNR, LPIPS and SSIM
across all view counts.

\begin{table*}[t]
\centering
\caption{\textbf{Pose accuracy across datasets.}
RPE$_t\downarrow$, RPE$_r\downarrow$, and ATE$\downarrow$ under the
NoPe-NeRF protocol \cite{bian2023nope,sturm2012iros}: poses are
converted to camera-to-world before Sim3-Umeyama alignment to the
COLMAP reference computed from the full dense view set. Bold values
indicate the best results.}
\label{tab:pose_all}
\resizebox{0.98\textwidth}{!}{
\begin{tabular}{l|c|ccc|ccc|ccc}
\hline
\textbf{Dataset} & \textbf{Method}
& \multicolumn{3}{c|}{RPE$_t$$\downarrow$}
& \multicolumn{3}{c|}{RPE$_r$$\downarrow$}
& \multicolumn{3}{c}{ATE$\downarrow$} \\
& & 3-view & 6-view & 12-view
& 3-view & 6-view & 12-view
& 3-view & 6-view & 12-view \\
\hline
\multirow{2}{*}{\textbf{T\&T}}
& InstantSplat
& \textbf{10.120} & 5.707 & 3.850
& \textbf{0.457} & 0.221 & 0.114
& \textbf{0.0405} & 0.0508 & 0.0523 \\
& \textbf{Ours}
& 10.153 & \textbf{3.028} & \textbf{1.892}
& 0.477 & \textbf{0.146} & \textbf{0.068}
& 0.0414 & \textbf{0.0244} & \textbf{0.0220} \\
\hline
\multirow{2}{*}{\textbf{MVImgNet}}
& InstantSplat
& 15.268 & 5.171 & 3.800
& 1.480 & 0.498 & 0.279
& 0.0561 & 0.0487 & 0.0496 \\
& \textbf{Ours}
& \textbf{5.313} & \textbf{2.008} & \textbf{0.844}
& \textbf{0.550} & \textbf{0.226} & \textbf{0.100}
& \textbf{0.0168} & \textbf{0.0130} & \textbf{0.0107} \\
\hline
\multirow{2}{*}{\textbf{LLFF}}
& InstantSplat
& 300.04 & 236.01 & 234.46
& 4.386 & 4.067 & 4.465
& 0.9487 & 1.6018 & 1.7497 \\
& \textbf{Ours}
& \textbf{263.34} & \textbf{207.78} & \textbf{195.90}
& \textbf{4.159} & \textbf{4.065} & \textbf{4.340}
& \textbf{0.8484} & \textbf{1.3973} & \textbf{1.4751} \\
\hline
\end{tabular}}
\end{table*}

Pose accuracy in Table \ref{tab:pose_all} follows the same
pattern. On T\&T the two pipelines are within
run-to-run noise at $3$ views, after which our pipeline opens a
substantial gap that grows with the view count, roughly halving
RPE$_t$ and ATE at $12$ views. On MVImgNet the margin is large
and consistent at every view count, with GGPT's cross-view
refinement load-bearing: raw VGGT alone is less pose-accurate
than the MASt3R baseline on these object-centric orbits
(Table \ref{tab:ablation-ggpt-pose}, \emph{w/o GGPT}). LLFF is dominated by a
handful of forward-facing scenes on which both feed-forward
predictors collapse; even so, our pipeline retains a small but
consistent margin on average across LLFF.

\subsection{Qualitative Results}
\label{sec:exp-qual}

We complement the quantitative evaluation with visual comparisons to
InstantSplat under the same sparse-view protocol. We examine both
novel-view rendering quality and the recovered camera trajectories.

\begin{figure*}[t]
\centering
\setlength{\tabcolsep}{1.5pt}
\renewcommand{\arraystretch}{1.0}
\begin{tabular}{cc cc cc}
 \multicolumn{2}{c}{\textbf{3 views}}
 & \multicolumn{2}{c}{\textbf{6 views}}
 & \multicolumn{2}{c}{\textbf{12 views}} \\
 \textbf{Ours} & \textbf{InstantSplat}
 & \textbf{Ours} & \textbf{InstantSplat}
 & \textbf{Ours} & \textbf{InstantSplat} \\
\includegraphics[width=0.155\linewidth]{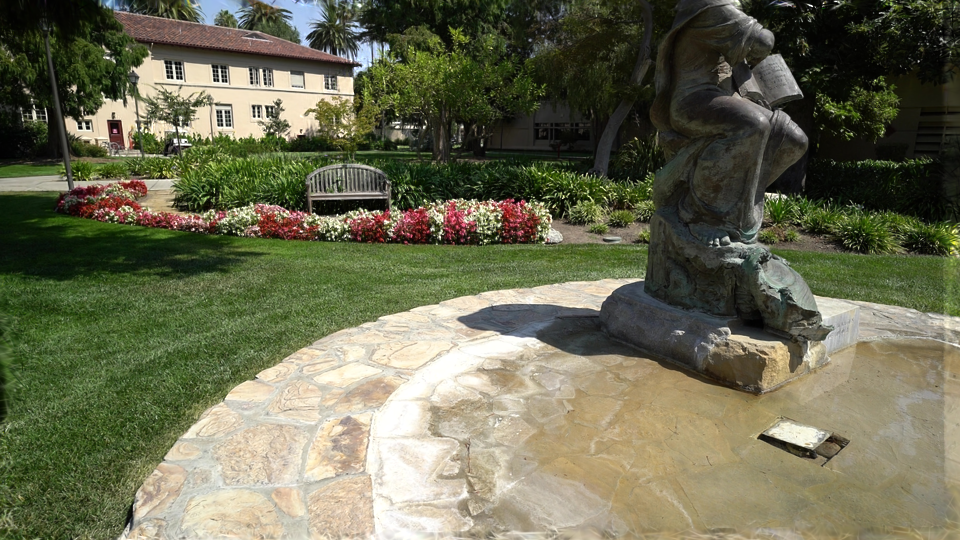}
 & \includegraphics[width=0.155\linewidth]{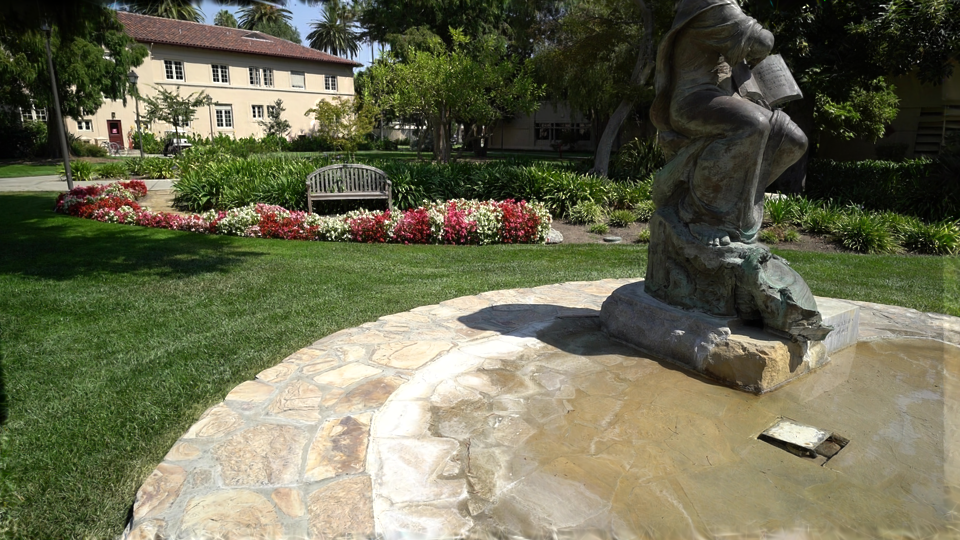}
 & \includegraphics[width=0.155\linewidth]{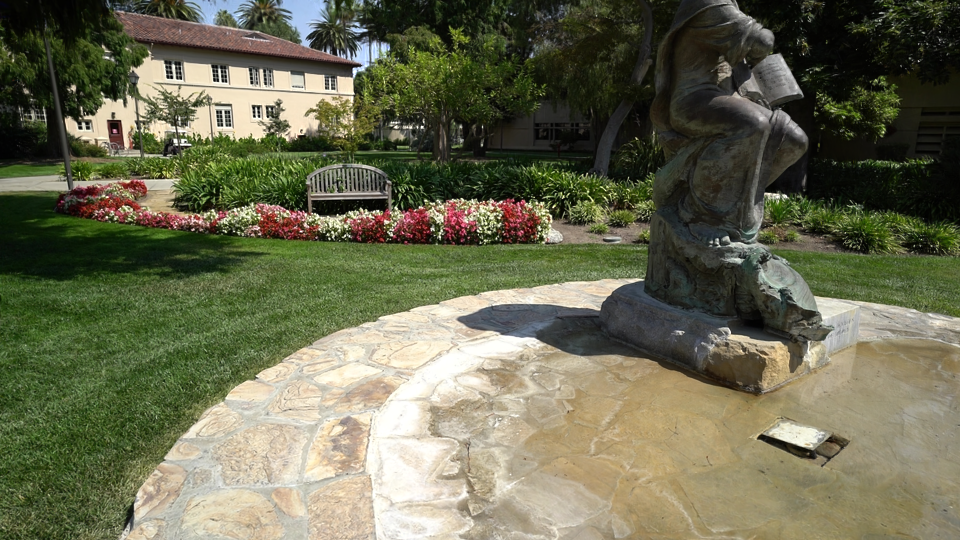}
 & \includegraphics[width=0.155\linewidth]{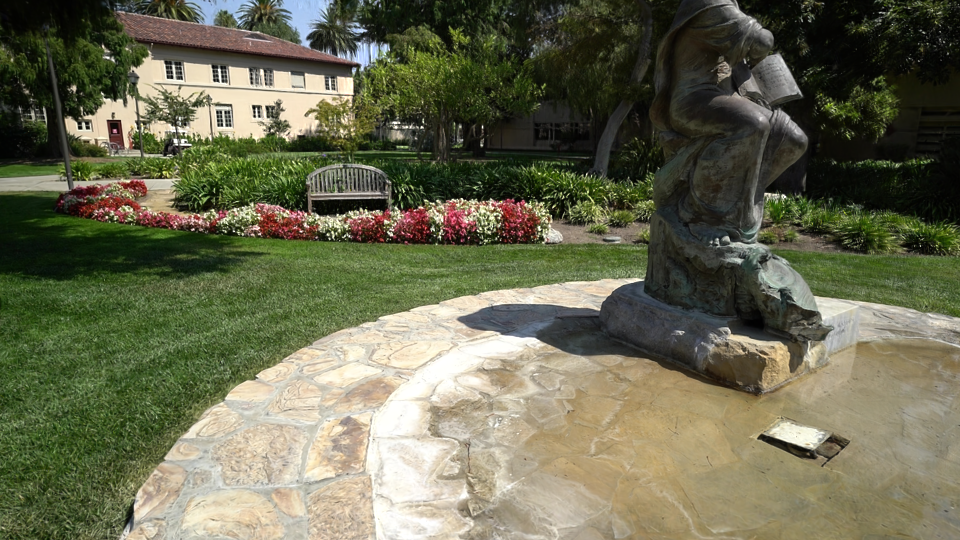}
 & \includegraphics[width=0.155\linewidth]{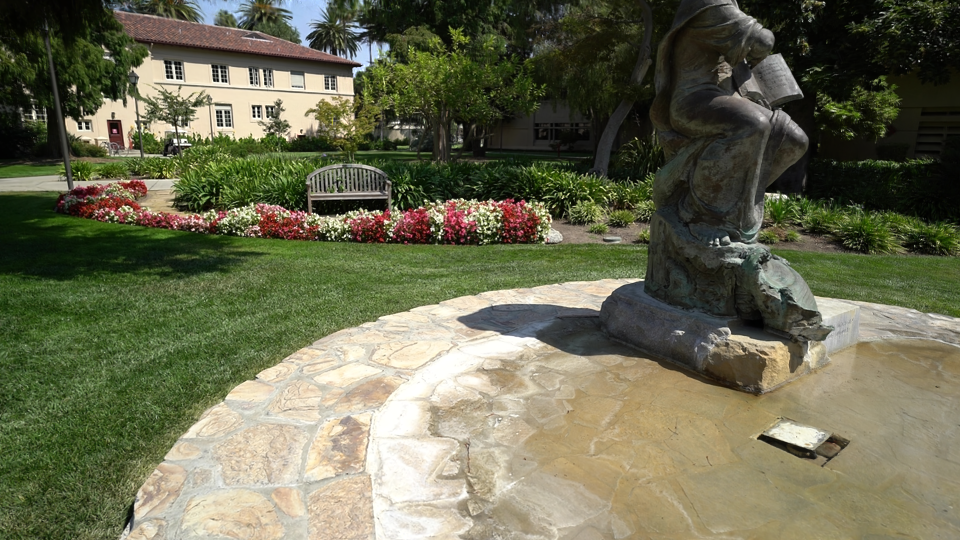}
 & \includegraphics[width=0.155\linewidth]{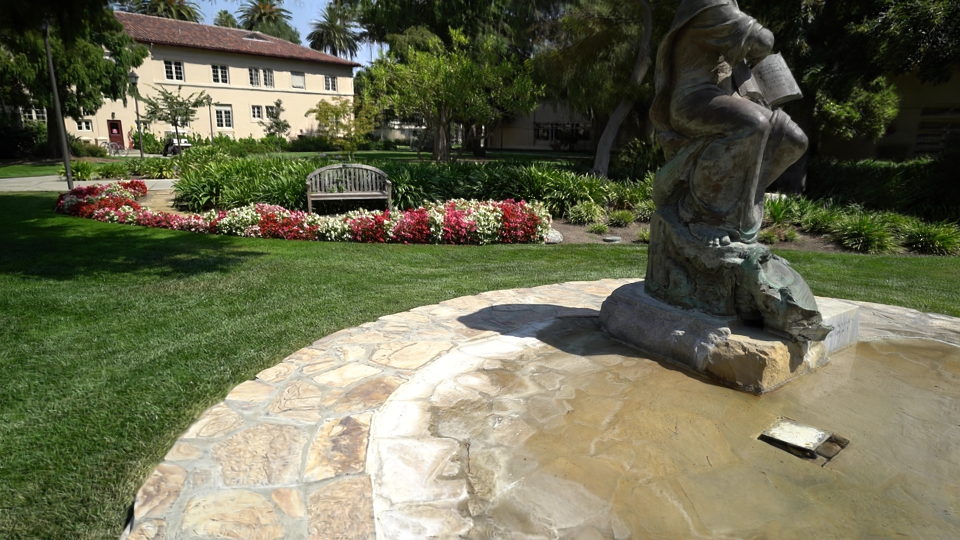} \\
\includegraphics[width=0.155\linewidth]{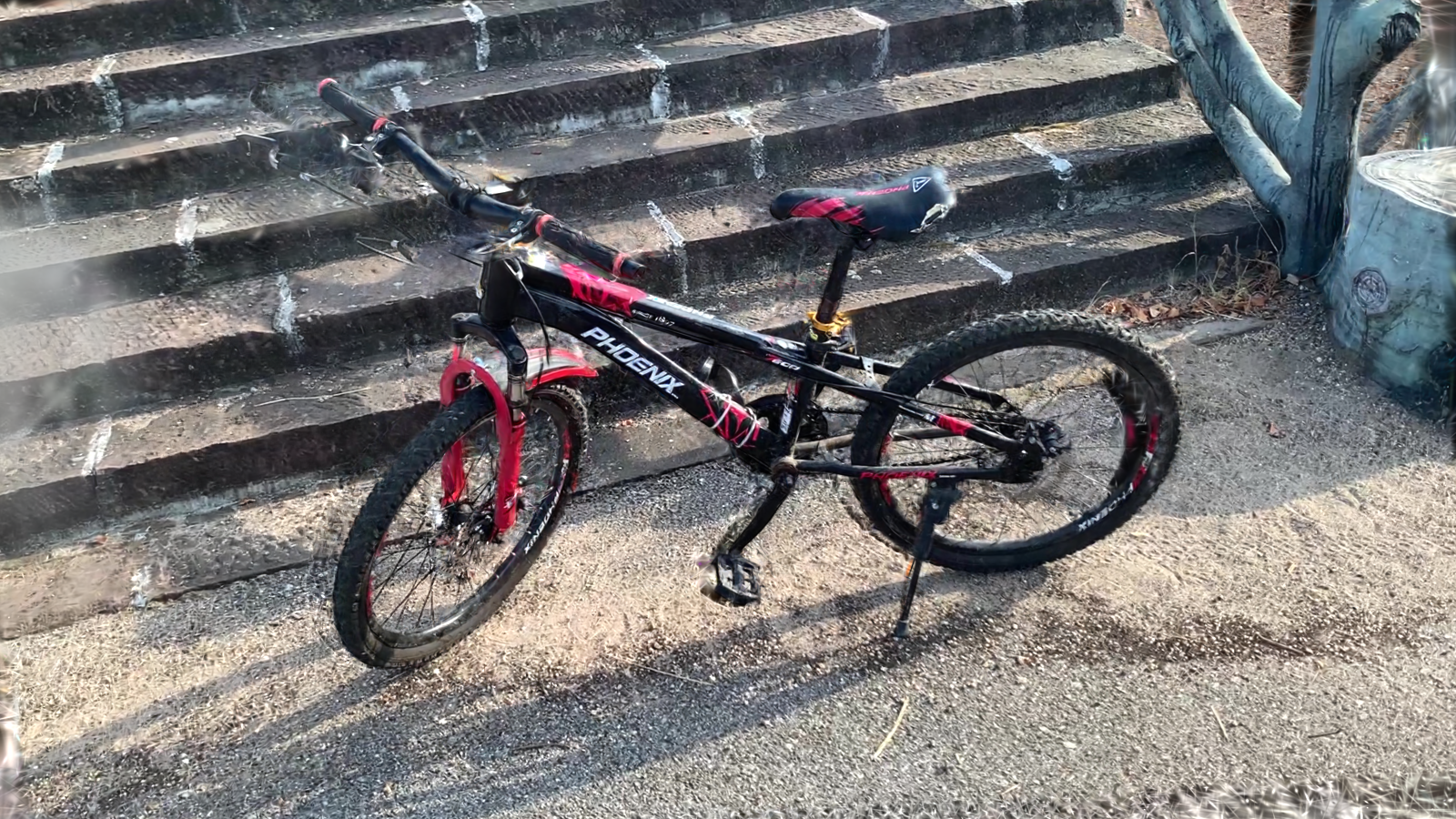}
 & \includegraphics[width=0.155\linewidth]{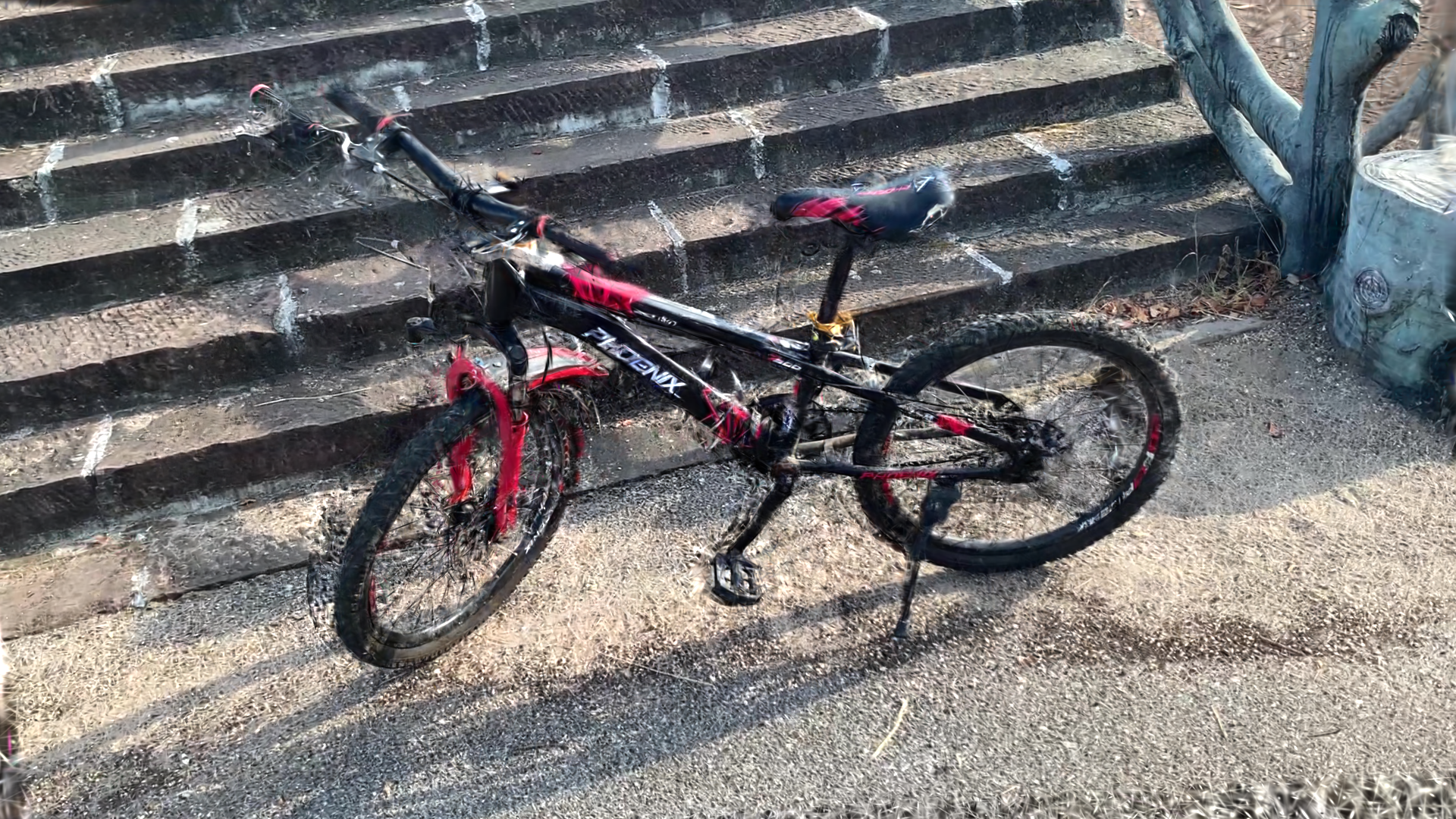}
 & \includegraphics[width=0.155\linewidth]{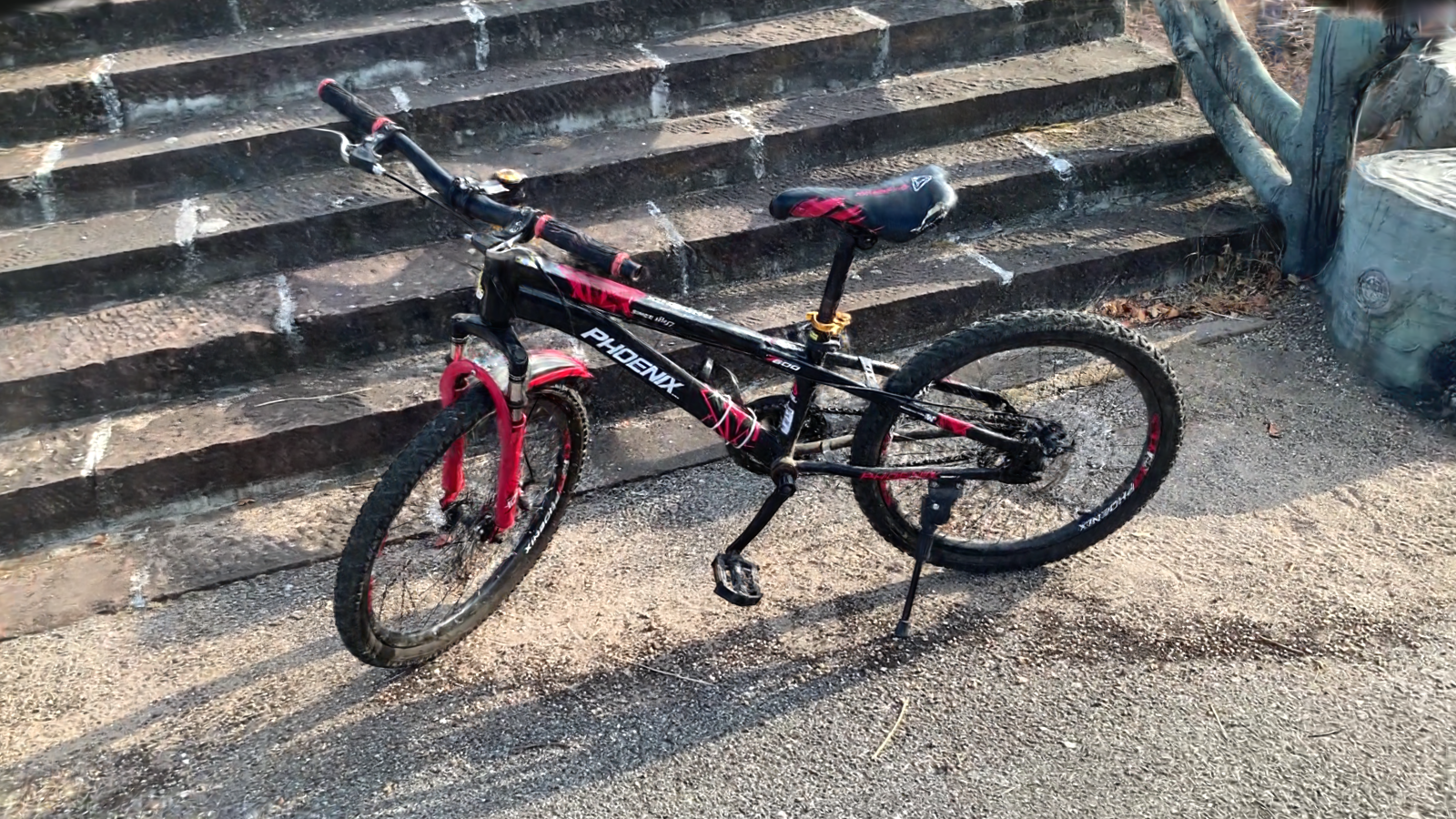}
 & \includegraphics[width=0.155\linewidth]{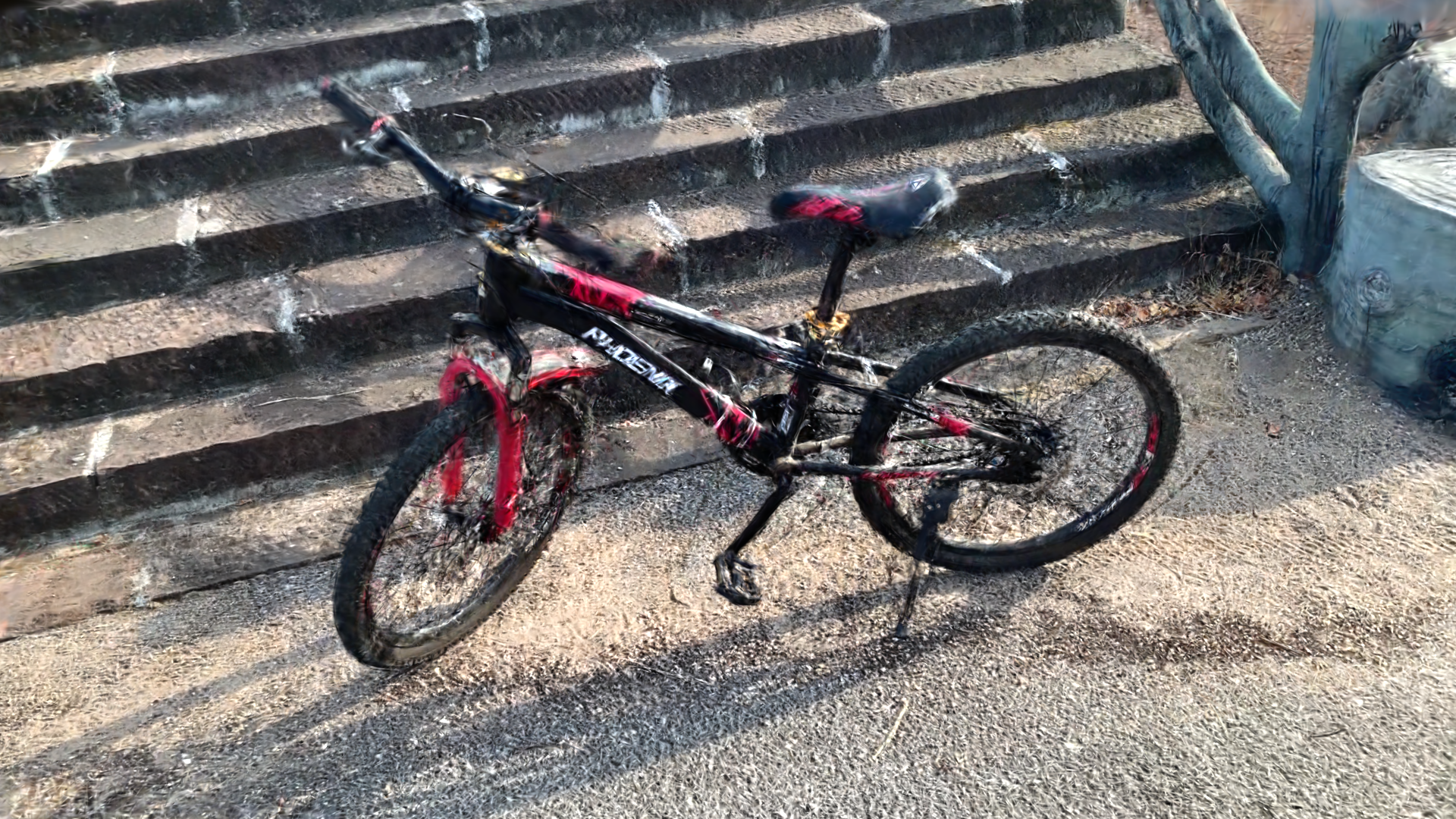}
 & \includegraphics[width=0.155\linewidth]{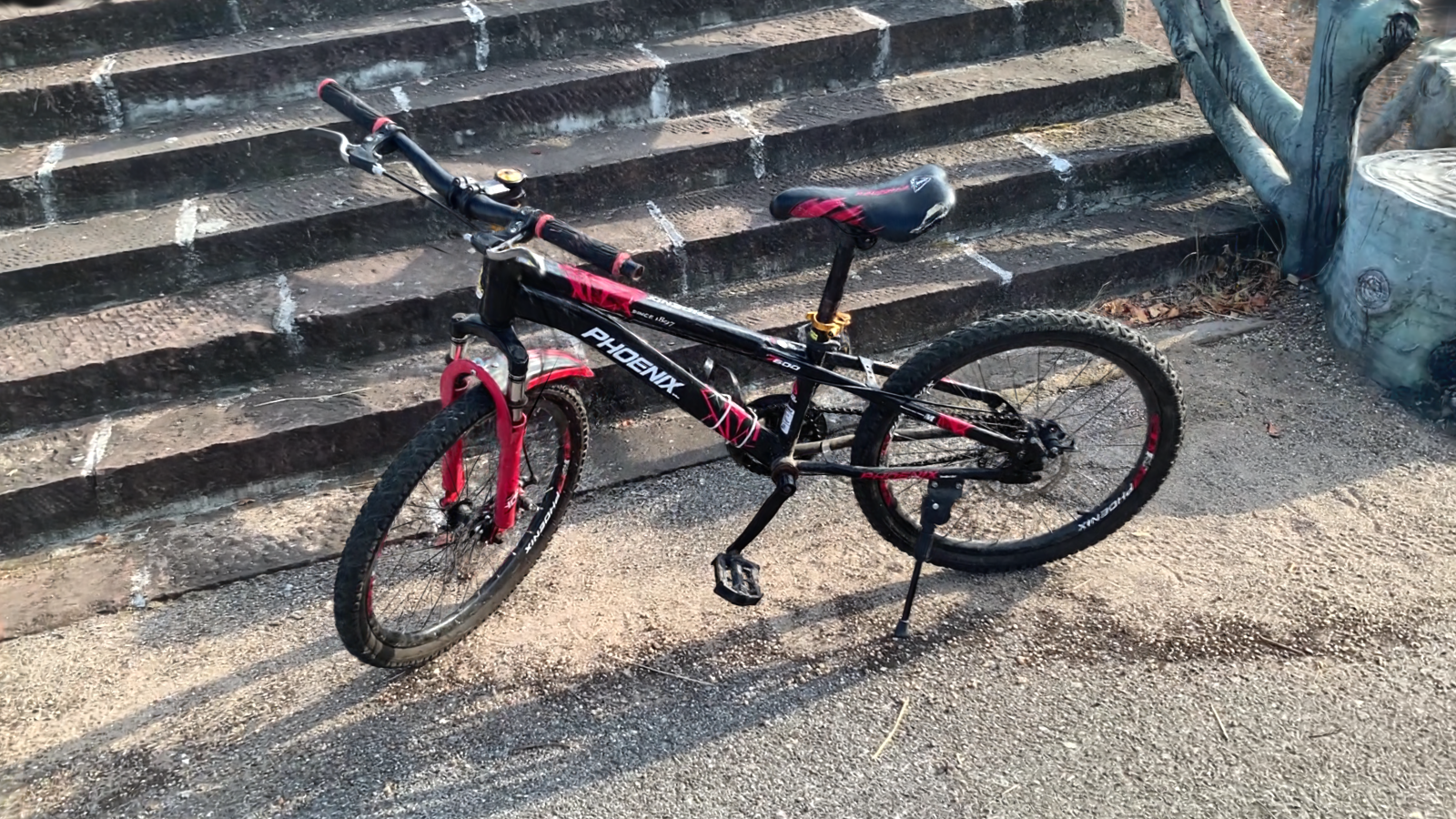}
 & \includegraphics[width=0.155\linewidth]{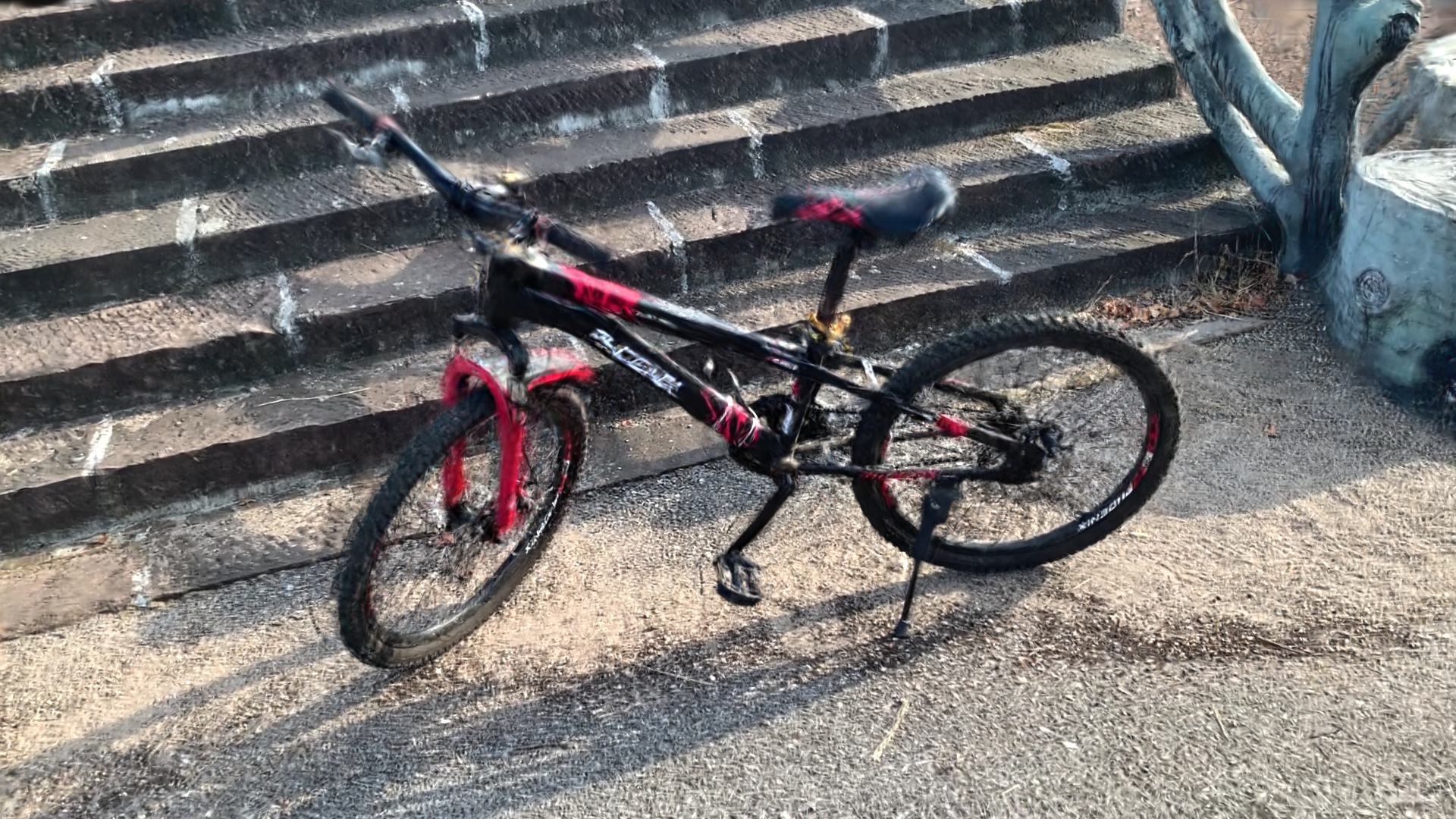} \\
\includegraphics[width=0.155\linewidth]{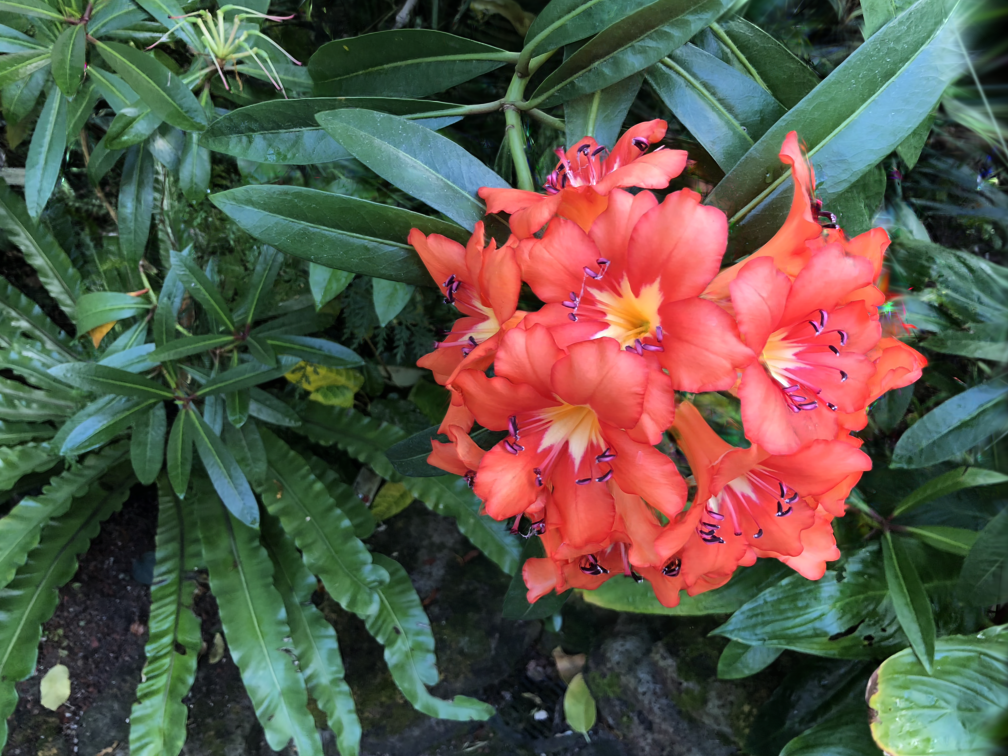}
 & \includegraphics[width=0.155\linewidth]{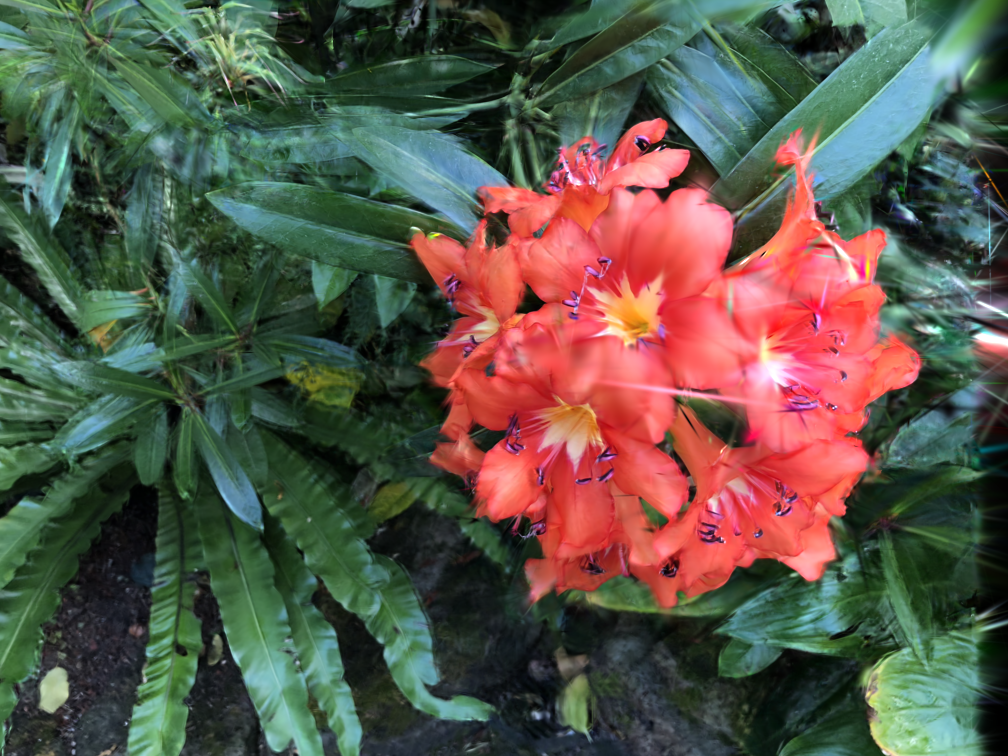}
 & \includegraphics[width=0.155\linewidth]{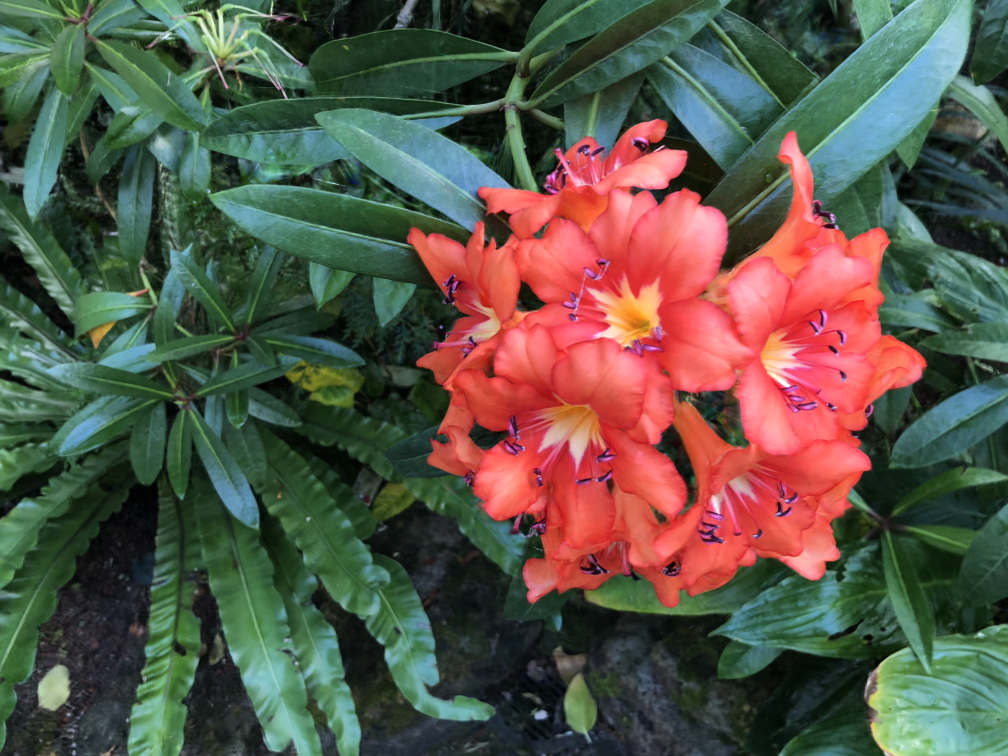}
 & \includegraphics[width=0.155\linewidth]{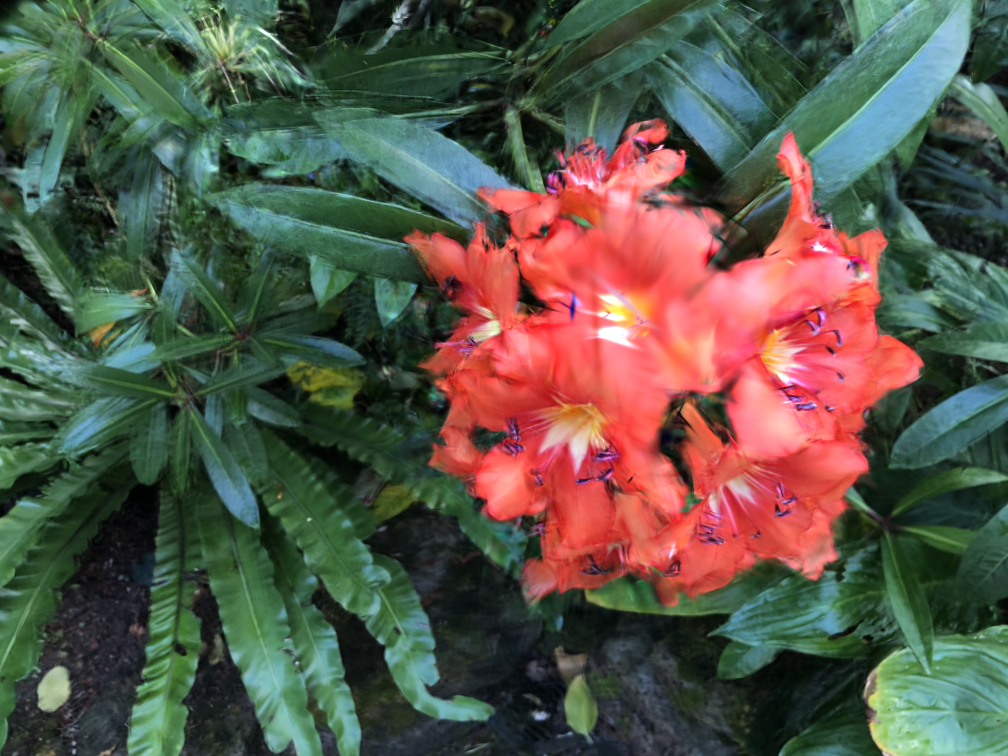}
 & \includegraphics[width=0.155\linewidth]{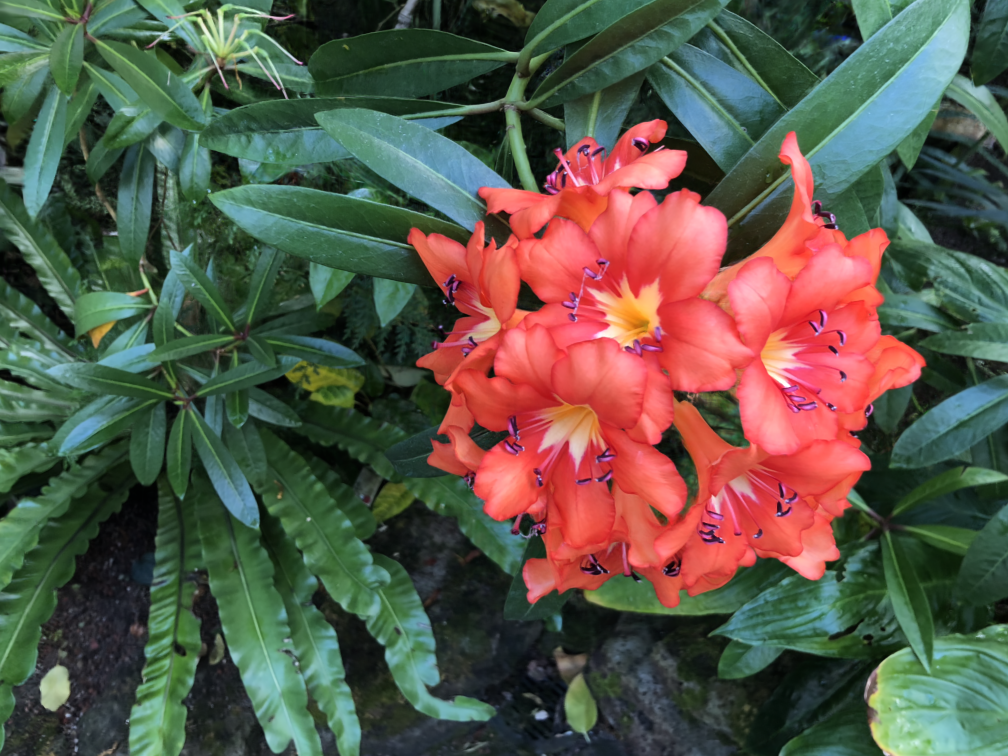}
 & \includegraphics[width=0.155\linewidth]{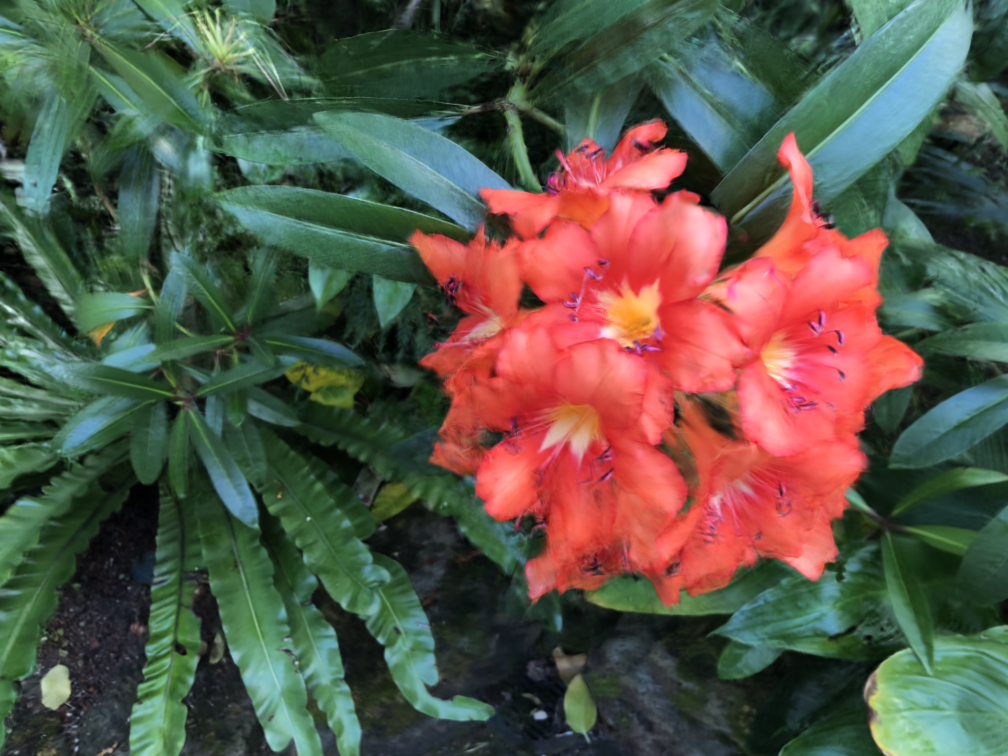} \\
\end{tabular}
\caption{\textbf{Rendering comparison across datasets and view
counts.} Top to bottom, the rows show held-out renderings on
T\&T \textit{Ignatius}, MVImgNet \textit{bicycle}, and LLFF
\textit{flower}. Our pipeline produces sharper geometry and
fewer ghosting artifacts than InstantSplat, with the gap
widening as the input views become more informative.}
\label{fig:qual_rendering}
\end{figure*}

Figure \ref{fig:qual_rendering} compares novel-view renderings on a
representative scene from each dataset. On the wide-baseline
\textit{Ignatius} scene from T\&T, both pipelines produce
plausible renderings and the differences are subtle, consistent with the
small quantitative margin on this dataset. On the object-centric
\textit{bicycle} orbit from MVImgNet, InstantSplat shows ghosting around
the bicycle frame and tires, whereas our pipeline preserves sharper
structure. On the forward-facing \textit{flower} scene from LLFF, our
method maintains cleaner petal boundaries, while the baseline exhibits
visible color bleeding. These visual differences are most pronounced on
MVImgNet and LLFF, matching the PSNR and LPIPS trends in
Table \ref{tab:sparse_all}.

\begin{figure}[t]
\centering
\setlength{\tabcolsep}{2pt}
\renewcommand{\arraystretch}{1.0}
\begin{tabular}{c c c c}
& \textbf{3 views} & \textbf{6 views} & \textbf{12 views} \\
\rotatebox{90}{\textbf{InstantSplat}}
 & \includegraphics[width=0.22\linewidth]{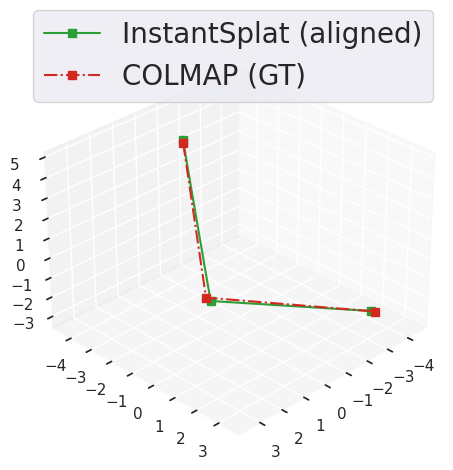}
 & \includegraphics[width=0.22\linewidth]{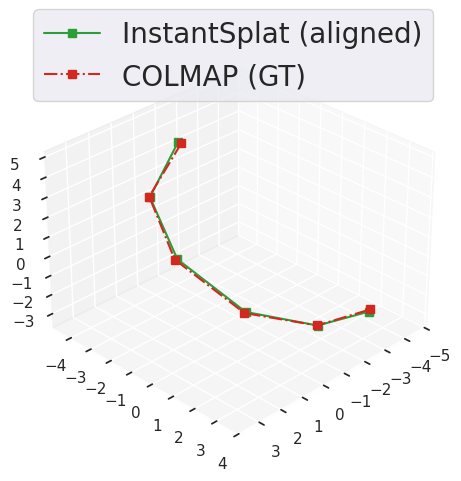}
 & \includegraphics[width=0.22\linewidth]{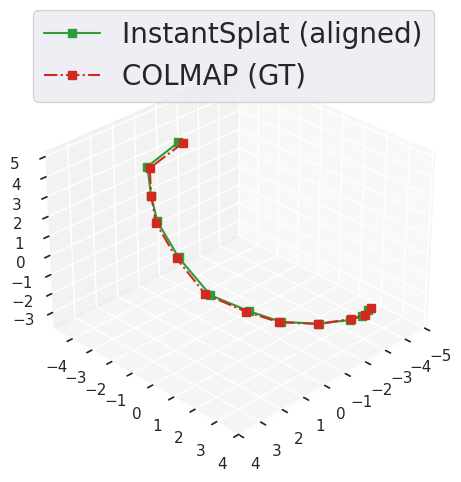} \\
\rotatebox{90}{\textbf{Ours}}
 & \includegraphics[width=0.22\linewidth]{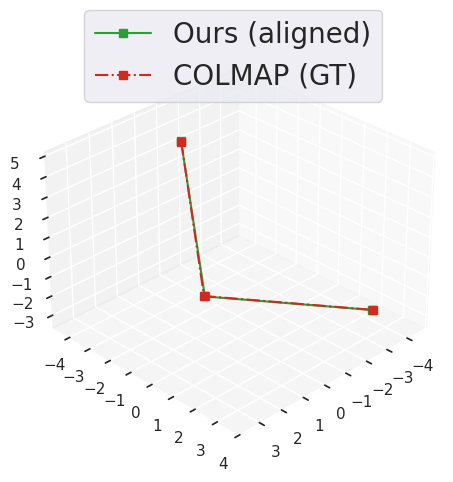}
 & \includegraphics[width=0.22\linewidth]{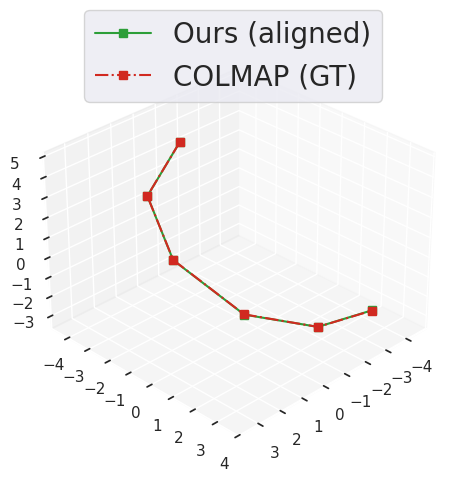}
 & \includegraphics[width=0.22\linewidth]{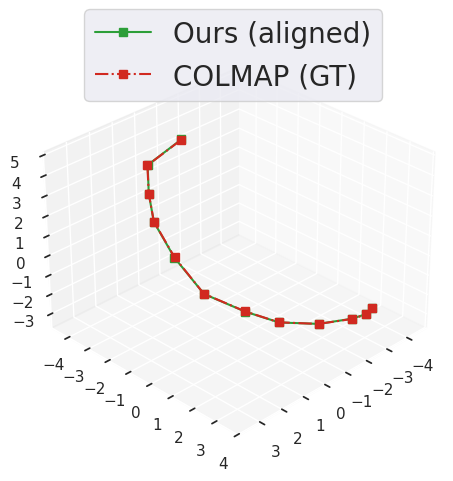} \\
\end{tabular}
\caption{Camera-pose visualizations under $3$, $6$, and $12$-view
settings on \textbf{MVImgNet (chair)}. The dashed red trajectory is ground
truth; the solid green trajectory is the prediction after
Sim3 Umeyama alignment \cite{bian2023nope,sturm2012iros}.}
\label{fig:poses_chair}
\end{figure}

\begin{figure}[t]
\centering
\setlength{\tabcolsep}{2pt}
\renewcommand{\arraystretch}{1.0}
\begin{tabular}{c c c c}
& \textbf{3 views} & \textbf{6 views} & \textbf{12 views} \\
\rotatebox{90}{\textbf{InstantSplat}}
 & \includegraphics[width=0.22\linewidth]{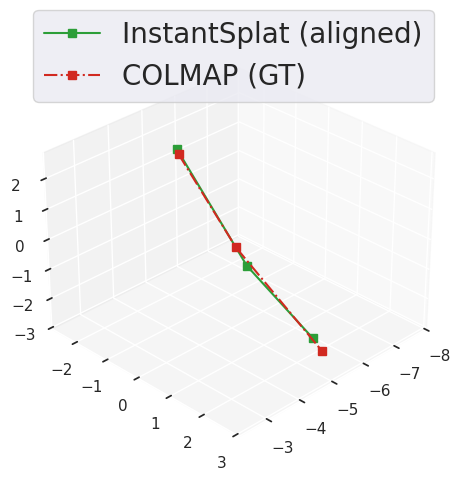}
 & \includegraphics[width=0.22\linewidth]{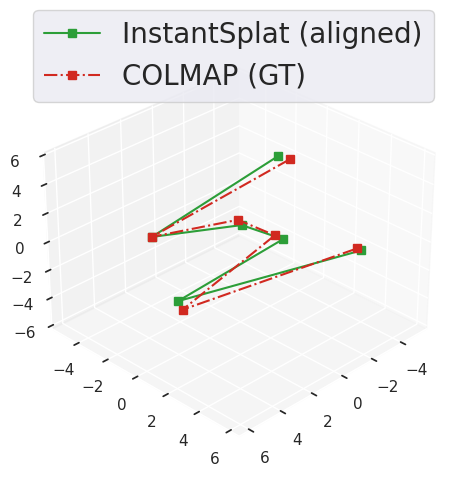}
 & \includegraphics[width=0.22\linewidth]{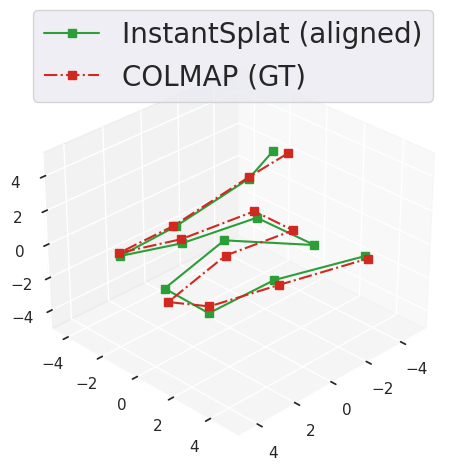} \\
\rotatebox{90}{\textbf{Ours}}
 & \includegraphics[width=0.22\linewidth]{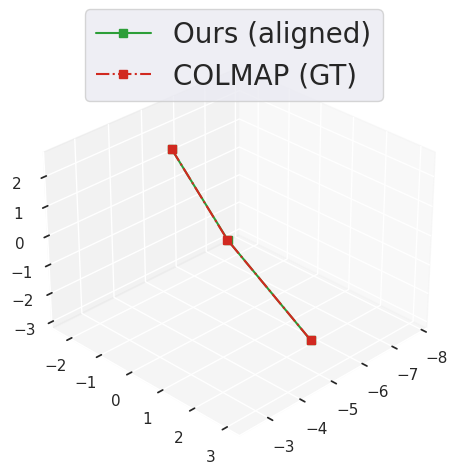}
 & \includegraphics[width=0.22\linewidth]{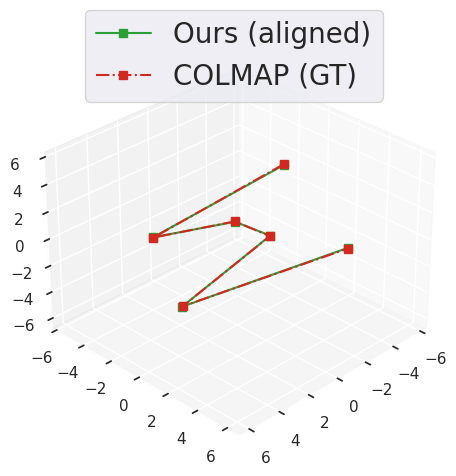}
 & \includegraphics[width=0.22\linewidth]{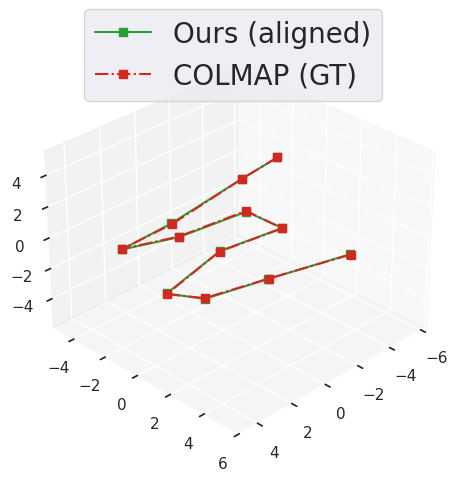} \\
\end{tabular}
\caption{Camera-pose visualizations under $3$, $6$, and $12$-view
settings on \textbf{LLFF (flower)}. The dashed red trajectory is ground
truth; the solid green trajectory is the prediction after
Sim3 Umeyama alignment \cite{bian2023nope,sturm2012iros}.}
\label{fig:poses_flower}
\end{figure}

Figures \ref{fig:poses_chair} and \ref{fig:poses_flower} visualize
the estimated camera trajectories against the COLMAP reference on
\textit{chair} from MVImgNet and \textit{flower} from LLFF. On
both scenes our trajectory tracks the reference accurately at
every view count. The contrast with InstantSplat is most visible
on \textit{flower}, where the InstantSplat path drifts
substantially from the reference along the zigzag scanning
motion, particularly at the bends, while ours remains aligned.
On \textit{chair}, the InstantSplat trajectory also stays close
to the reference in absolute terms, with only small lateral
offsets along the orbit that become apparent on close inspection.

\subsection{Ablations and Analysis}
\label{sec:exp-ablation}
We ablate the adaptations of Section \ref{sec:method} by removing
one component at a time and re-running the full pipeline on all
T\&T and MVImgNet scenes. Since the per-seed PSNR
spread on the full pipeline stays below $0.25$ dB
(Section \ref{sec:exp-baselines}), ablations are reported with a
single seed.

\begin{figure*}[t]
\centering
\setlength{\tabcolsep}{1.5pt}
\renewcommand{\arraystretch}{1.0}
\begin{tabular}{c c c c}
 & \textbf{3 views} & \textbf{6 views} & \textbf{12 views} \\
\rotatebox{90}{\textbf{Ours}}
 & \includegraphics[width=0.31\linewidth]{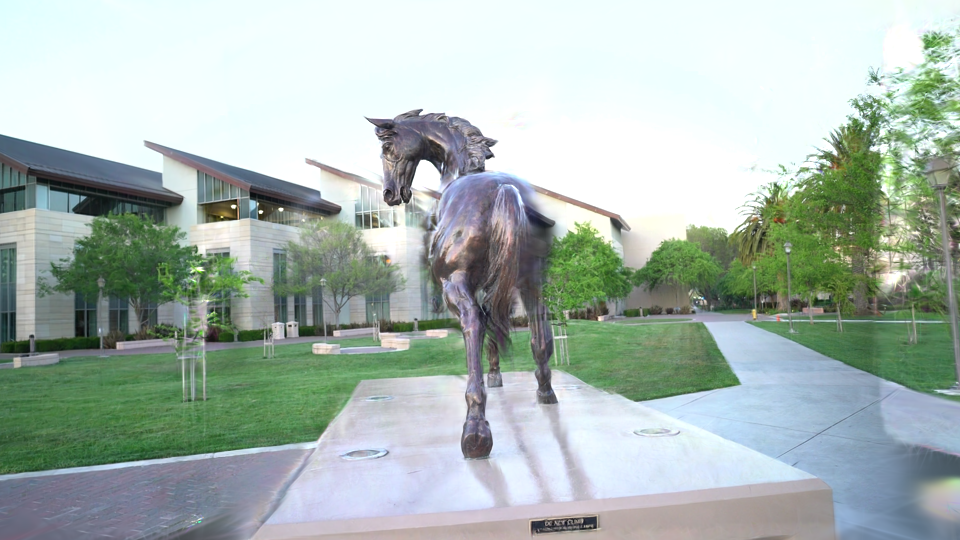}
 & \includegraphics[width=0.31\linewidth]{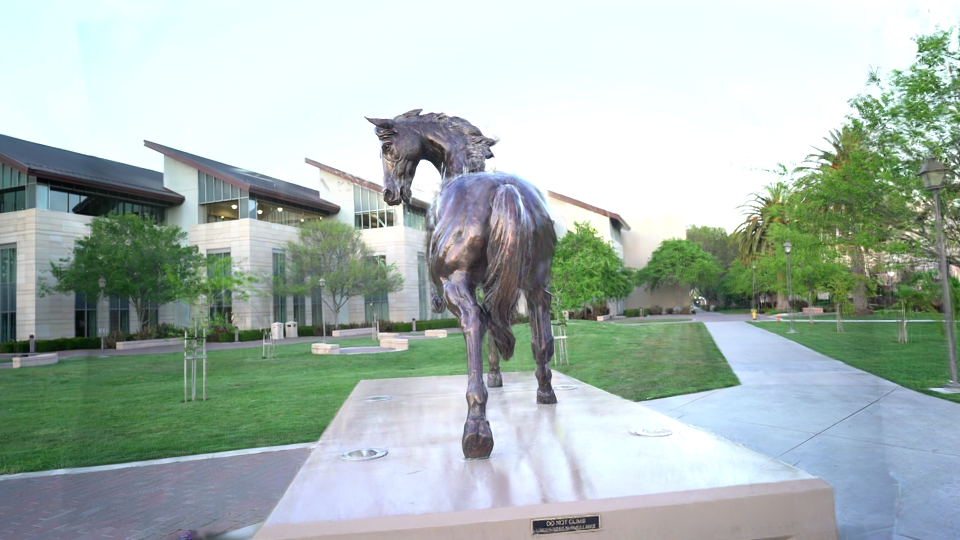}
 & \includegraphics[width=0.31\linewidth]{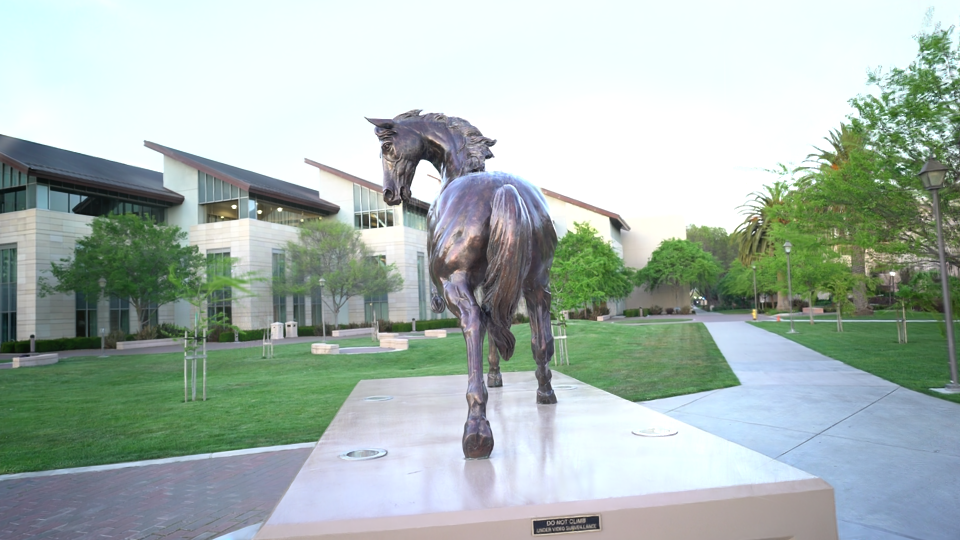} \\
\rotatebox{90}{\textbf{w/o NP}}
 & \includegraphics[width=0.31\linewidth]{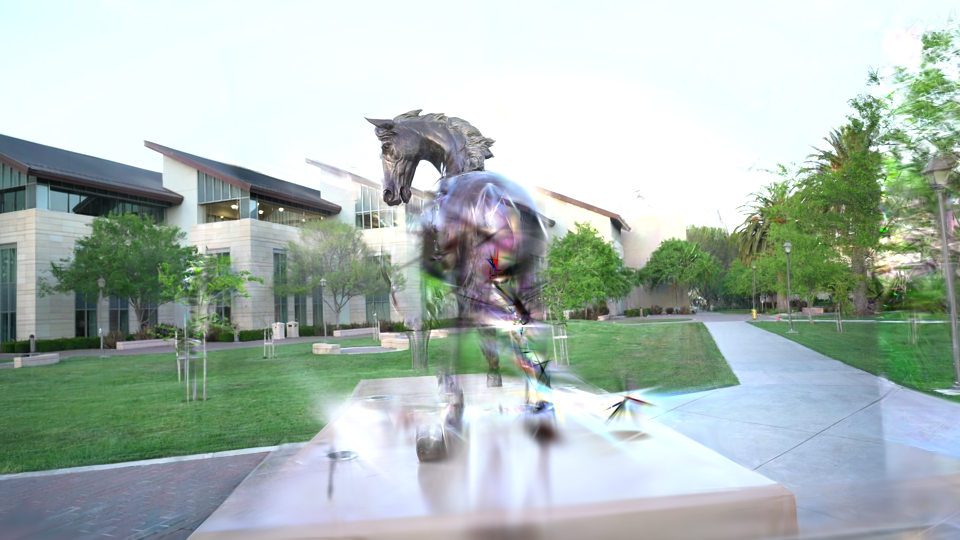}
 & \includegraphics[width=0.31\linewidth]{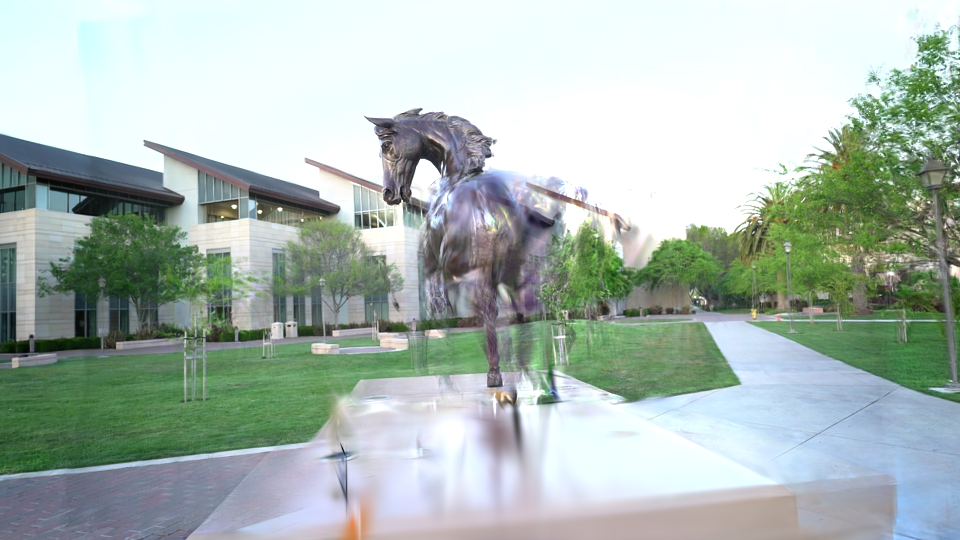}
 & \includegraphics[width=0.31\linewidth]{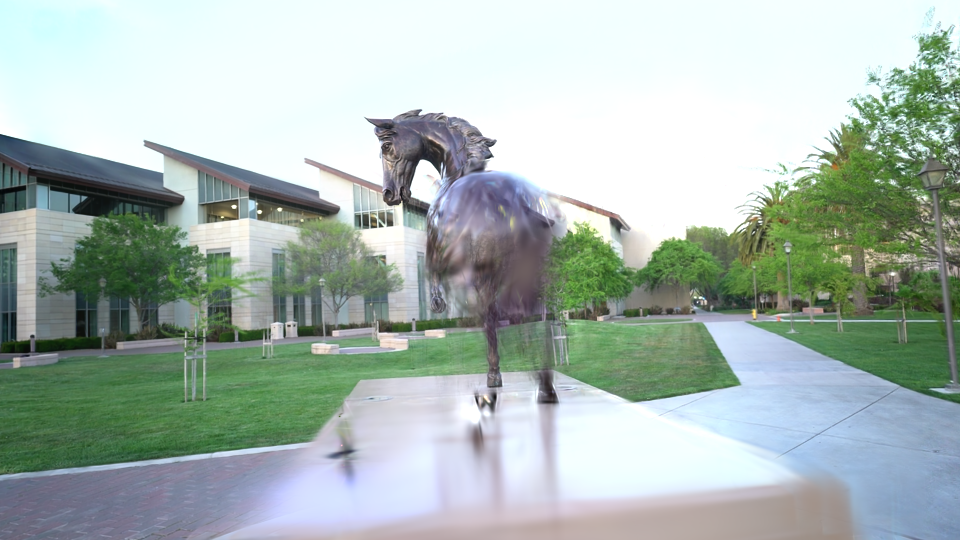} \\
\end{tabular}
\caption{\textbf{Effect of removing the scale-aware near-plane on
\textit{Horse}.} Held-out renderings at $3$, $6$, and $12$ input
views. Without the scale-aware near-plane, the foreground horse
statue is blurred and the silhouette is poorly recovered, whereas
our pipeline produces sharp geometry at every view count.}
\label{fig:np_ablation_horse}
\end{figure*}

\paragraph{Scale-aware near-plane.}
We replace $z_{\mathrm{near}}=\alpha\,\rho$ with the vanilla 3DGS default
$0.2$. The effect is strongly scene-dependent
(Table \ref{tab:ablation-nearplane}). On T\&T the
adaptation is essential: removing it degrades every metric at every
view count, with dataset-average PSNR drops up to $0.94$ dB and LPIPS
rises up to $0.015$, reaching $4.74$ dB and $0.071$ on individual
close-range captures (Horse, Ballroom, Church;
Table \ref{tab:ablation-nearplane-closerange}), with the
foreground horse statue visibly degraded when the fix is removed
(Fig. \ref{fig:np_ablation_horse}). On MVImgNet the
effect is marginal in the opposite direction: object-centric
orbits place the foreground comfortably beyond $0.2$, so our
rule admits some additional near-range Gaussians that do not
contribute to held-out views. The scale-aware
near-plane therefore acts as a scene-agnostic default: essential
on close-range captures and negligibly costly on far-foreground
orbits.

\begin{table*}[t]
\centering
\caption{\textbf{Scale-aware near-plane ablation.} Dataset
averages of the full pipeline \emph{Ours} versus the same
pipeline with the scale-aware near-plane replaced by the
vanilla 3DGS default of $0.2$, denoted \emph{w/o NP}. The
adaptation is essential on T\&T and approximately neutral on
MVImgNet. Bold values indicate the best results.}
\label{tab:ablation-nearplane}
\resizebox{0.98\textwidth}{!}{
\begin{tabular}{l|c|ccc|ccc|ccc}
\hline
\textbf{Dataset} & \textbf{Method}
& \multicolumn{3}{c|}{PSNR$\uparrow$}
& \multicolumn{3}{c|}{LPIPS$\downarrow$}
& \multicolumn{3}{c}{SSIM$\uparrow$} \\
& & 3-view & 6-view & 12-view
& 3-view & 6-view & 12-view
& 3-view & 6-view & 12-view \\
\hline
\multirow{2}{*}{\textbf{T\&T}}
& w/o NP
& 22.04 & 25.70 & 27.93
& 0.180 & 0.124 & 0.102
& 0.759 & 0.852 & 0.891 \\
& \textbf{Ours}
& \textbf{22.63} & \textbf{26.45} & \textbf{28.87}
& \textbf{0.165} & \textbf{0.111} & \textbf{0.087}
& \textbf{0.771} & \textbf{0.860} & \textbf{0.903} \\
\hline
\multirow{2}{*}{\textbf{MVImgNet}}
& w/o NP
& \textbf{18.47} & \textbf{22.74} & \textbf{25.72}
& \textbf{0.347} & \textbf{0.224} & \textbf{0.170}
& \textbf{0.598} & \textbf{0.761} & \textbf{0.838} \\
& \textbf{Ours}
& 18.45 & 22.45 & 25.27
& 0.355 & 0.243 & 0.191
& 0.579 & 0.727 & 0.814 \\
\hline
\end{tabular}}
\end{table*}

\begin{table*}[t]
\centering
\caption{\textbf{Per-scene impact on close-range T\&T
captures.} On scenes where VGGT places the foreground close to the
training cameras, removing the scale-aware near-plane causes large
degradations in both PSNR and LPIPS at every view count.
Bold values indicate the best results.}
\label{tab:ablation-nearplane-closerange}
\resizebox{0.98\textwidth}{!}{
\begin{tabular}{l|c|ccc|ccc|ccc}
\hline
\textbf{Scene} & \textbf{Method}
& \multicolumn{3}{c|}{PSNR$\uparrow$}
& \multicolumn{3}{c|}{LPIPS$\downarrow$}
& \multicolumn{3}{c}{SSIM$\uparrow$} \\
& & 3-view & 6-view & 12-view
& 3-view & 6-view & 12-view
& 3-view & 6-view & 12-view \\
\hline
\multirow{2}{*}{\textbf{Horse}}
& w/o NP
& 20.90 & 23.37 & 25.16
& 0.187 & 0.143 & 0.127
& 0.775 & 0.854 & 0.887 \\
& \textbf{Ours}
& \textbf{23.21} & \textbf{27.49} & \textbf{29.90}
& \textbf{0.127} & \textbf{0.074} & \textbf{0.056}
& \textbf{0.826} & \textbf{0.915} & \textbf{0.940} \\
\hline
\multirow{2}{*}{\textbf{Ballroom}}
& w/o NP
& 23.85 & 27.71 & 30.21
& 0.100 & 0.061 & 0.048
& 0.851 & 0.919 & 0.947 \\
& \textbf{Ours}
& \textbf{24.93} & \textbf{28.80} & \textbf{31.20}
& \textbf{0.094} & \textbf{0.057} & \textbf{0.044}
& \textbf{0.859} & \textbf{0.925} & \textbf{0.951} \\
\hline
\multirow{2}{*}{\textbf{Church}}
& w/o NP
& 18.11 & 20.65 & 22.56
& 0.246 & 0.181 & 0.158
& 0.657 & 0.759 & 0.808 \\
& \textbf{Ours}
& \textbf{19.10} & \textbf{21.35} & \textbf{23.26}
& \textbf{0.224} & \textbf{0.166} & \textbf{0.143}
& \textbf{0.679} & \textbf{0.770} & \textbf{0.827} \\
\hline
\end{tabular}}
\end{table*}

\paragraph{GGPT refinement and DLT recalibration.}
We ablate the GGPT refinement stage by removing it entirely,
leaving the raw VGGT initialization. We also test the joint
contribution of our sparse-view DLT recalibration and the
raw-VGGT fallback by reverting both to GGPT's default
thresholds with no fallback. Rendering quality is reported in
Table \ref{tab:ablation-ggpt} and pose accuracy in
Table \ref{tab:ablation-ggpt-pose}.

Removing GGPT entirely produces qualitatively different
regressions across datasets. On T\&T it is a moderate but
consistent rendering regression while pose accuracy is largely
preserved: raw VGGT gives tighter rotational and absolute errors
at the sparsest setting, and our pipeline recovers a more
accurate translation component at every view count. On MVImgNet
both rendering and pose collapse, with PSNR dropping by up to
$3.94$ dB at $12$ views and absolute trajectory error growing by
roughly an order of magnitude. The gap is driven by harder
object-centric orbits such as \textit{chair}, \textit{table},
and \textit{ladder}, where raw VGGT depths disagree across
views.

\begin{figure*}[t]
\centering
\setlength{\tabcolsep}{1.5pt}
\renewcommand{\arraystretch}{1.0}
\begin{tabular}{c c c}
 & \textbf{\textit{Horse} ($3$ views)} & \textbf{\textit{Car} ($12$ views)} \\
\rotatebox{90}{\textbf{Ours}}
 & \includegraphics[width=0.36\linewidth]{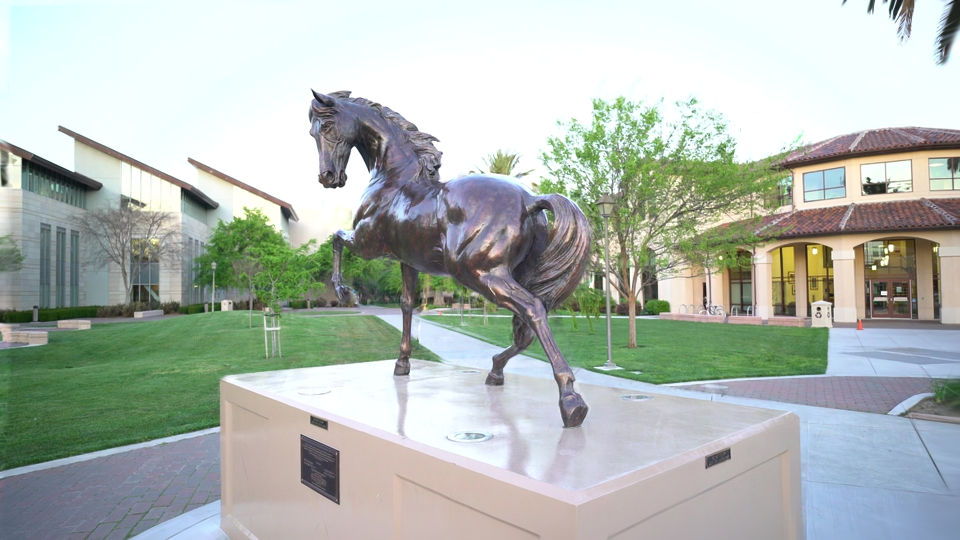}
 & \includegraphics[width=0.36\linewidth]{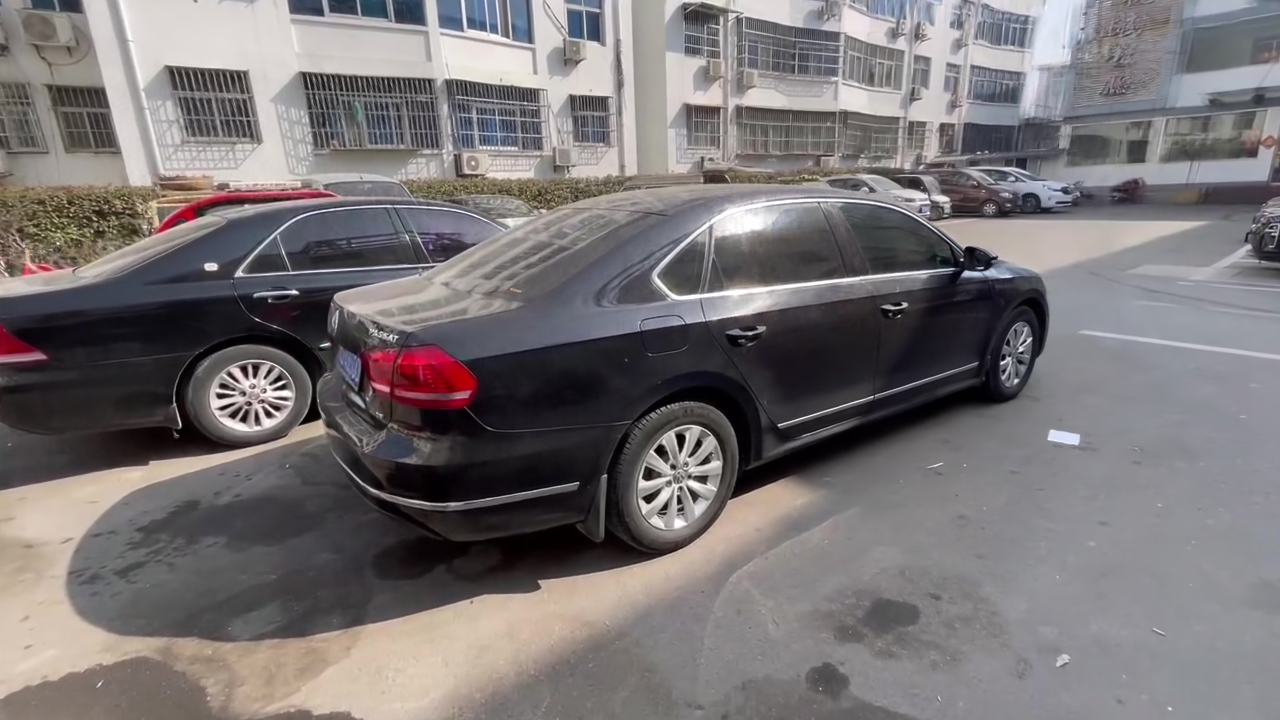} \\
\rotatebox{90}{\textbf{w/o DLT \& FF}}
 & \includegraphics[width=0.36\linewidth]{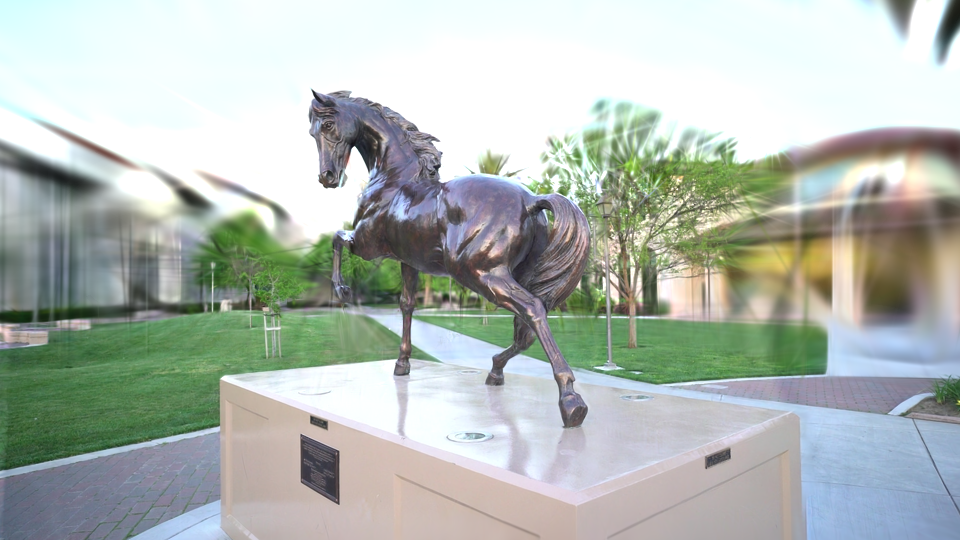}
 & \includegraphics[width=0.36\linewidth]{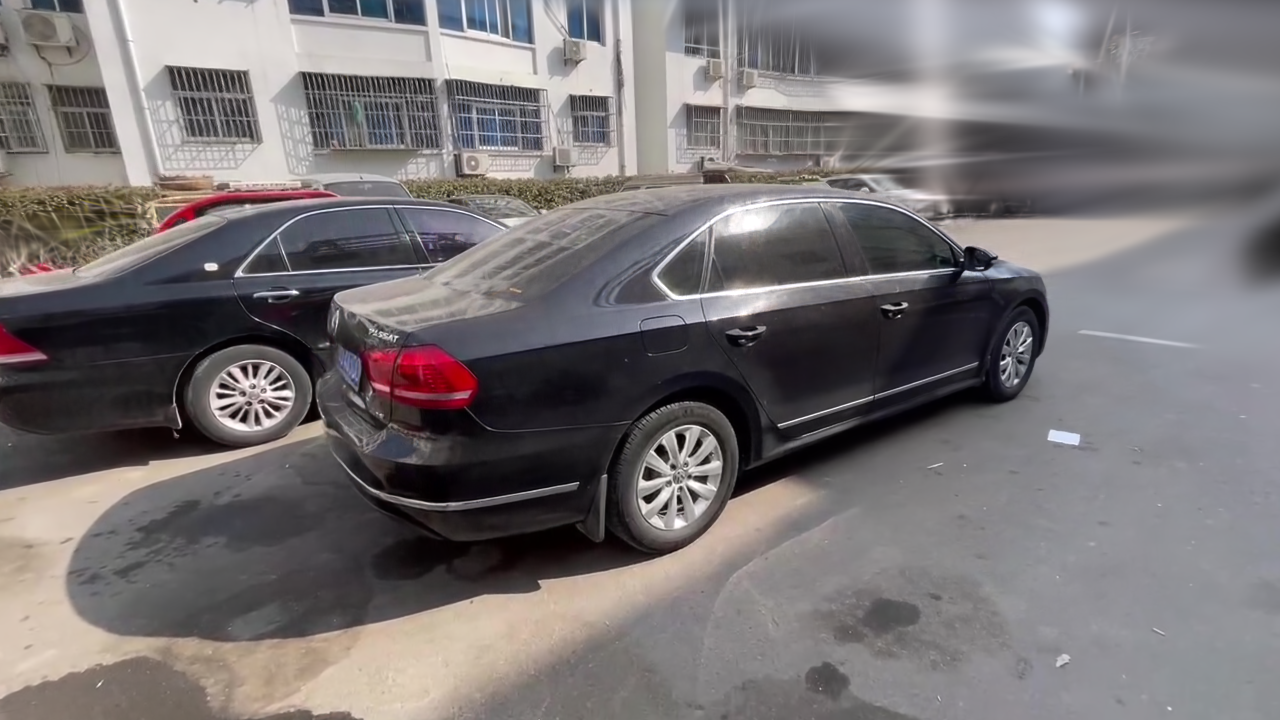} \\
\end{tabular}
\caption{\textbf{Coverage failure when both DLT recalibration and
FF fallback are removed.} Held-out renderings on \textit{Horse}
at $3$ views and \textit{car} at $12$ views. Missing boundary
geometry produces elongated Gaussians, illustrating the
importance of preserving cloud coverage during initialization.}
\label{fig:corner_artifact}
\end{figure*}

Removing both the DLT recalibration and the FF fallback at the
same time isolates the joint coverage role of these two
adaptations. On T\&T this combined removal yields a
clear and consistent rendering regression at every view count;
visibly elongated Gaussians appear at the trajectory boundaries
where the cloud is left under-covered
(Fig. \ref{fig:corner_artifact}). On MVImgNet the same removal
is approximately neutral on rendering: our recipe wins on
the sparsest setting ($3$-view), while GGPT's defaults edge out
our recipe by a small margin at $6$ and $12$ views,
and the more strictly verified cloud yields slightly tighter
pose estimates at every view count. Our recipe therefore
trades a small loss on MVImgNet's denser, well-conditioned
object orbits for a substantial gain on T\&T's wider,
close-range scenes, where sparse-view triangulation is most
fragile.

\begin{table*}[t]
\centering
\caption{\textbf{GGPT refinement and triangulation-threshold
ablations.} Dataset averages of the full pipeline versus two
ablations of the GGPT refinement stage. \emph{w/o GGPT} removes
GGPT entirely and falls back to the raw VGGT initialization.
\emph{w/o DLT \& FF} reverts our triangulation thresholds to
GGPT's defaults and removes the raw-VGGT coverage fallback.
Bold values indicate the best results.}
\label{tab:ablation-ggpt}
\resizebox{0.98\textwidth}{!}{
\begin{tabular}{l|c|ccc|ccc|ccc}
\hline
\textbf{Dataset} & \textbf{Method}
& \multicolumn{3}{c|}{PSNR$\uparrow$}
& \multicolumn{3}{c|}{LPIPS$\downarrow$}
& \multicolumn{3}{c}{SSIM$\uparrow$} \\
& & 3-view & 6-view & 12-view
& 3-view & 6-view & 12-view
& 3-view & 6-view & 12-view \\
\hline
\multirow{3}{*}{\textbf{T\&T}}
& w/o GGPT
& 22.38 & 25.54 & 27.84
& 0.175 & 0.127 & 0.104
& 0.761 & 0.844 & 0.885 \\
& w/o DLT \& FF
& 21.06 & 25.10 & 27.02
& 0.207 & 0.136 & 0.114
& 0.740 & 0.846 & 0.879 \\
& \textbf{Ours}
& \textbf{22.63} & \textbf{26.45} & \textbf{28.87}
& \textbf{0.165} & \textbf{0.111} & \textbf{0.087}
& \textbf{0.771} & \textbf{0.860} & \textbf{0.903} \\
\hline
\multirow{3}{*}{\textbf{MVImgNet}}
& w/o GGPT
& 17.38 & 19.62 & 21.33
& 0.402 & 0.346 & 0.316
& 0.532 & 0.595 & 0.662 \\
& w/o DLT \& FF
& 17.69 & \textbf{22.85} & \textbf{25.54}
& 0.382 & \textbf{0.223} & \textbf{0.172}
& 0.563 & \textbf{0.768} & \textbf{0.838} \\
& \textbf{Ours}
& \textbf{18.45} & 22.45 & 25.27
& \textbf{0.355} & 0.243 & 0.191
& \textbf{0.579} & 0.727 & 0.814 \\
\hline
\end{tabular}}
\end{table*}

\begin{table*}[t]
\centering
\caption{\textbf{Pose accuracy under the GGPT refinement and DLT
recalibration ablations.} RPE$_t\downarrow$, RPE$_r\downarrow$, and
ATE$\downarrow$ under the NoPe-NeRF
protocol \cite{bian2023nope,sturm2012iros}. Bold values indicate the
best results.}
\label{tab:ablation-ggpt-pose}
\resizebox{0.98\textwidth}{!}{
\begin{tabular}{l|c|ccc|ccc|ccc}
\hline
\textbf{Dataset} & \textbf{Method}
& \multicolumn{3}{c|}{RPE$_t\downarrow$}
& \multicolumn{3}{c|}{RPE$_r\downarrow$}
& \multicolumn{3}{c}{ATE$\downarrow$} \\
& & 3-view & 6-view & 12-view
& 3-view & 6-view & 12-view
& 3-view & 6-view & 12-view \\
\hline
\multirow{3}{*}{\textbf{T\&T}}
& w/o GGPT
& 12.592 & 4.278 & 2.454
& \textbf{0.335} & \textbf{0.135} & 0.071
& \textbf{0.0373} & 0.0268 & 0.0290 \\
& w/o DLT \& FF
& \textbf{9.568} & 3.049 & \textbf{1.818}
& 0.488 & 0.148 & 0.071
& 0.0394 & 0.0256 & \textbf{0.0219} \\
& \textbf{Ours}
& 10.153 & \textbf{3.028} & 1.892
& 0.477 & 0.146 & \textbf{0.068}
& 0.0414 & \textbf{0.0244} & 0.0220 \\
\hline
\multirow{3}{*}{\textbf{MVImgNet}}
& w/o GGPT
& 20.100 & 15.370 & 9.002
& 2.014 & 0.928 & 0.599
& 0.0731 & 0.1120 & 0.1011 \\
& w/o DLT \& FF
& \textbf{3.577} & \textbf{1.294} & \textbf{0.669}
& \textbf{0.468} & \textbf{0.187} & \textbf{0.088}
& \textbf{0.0121} & \textbf{0.0088} & \textbf{0.0086} \\
& \textbf{Ours}
& 5.313 & 2.008 & 0.844
& 0.550 & 0.226 & 0.100
& 0.0168 & 0.0130 & 0.0107 \\
\hline
\end{tabular}}
\end{table*}

\section{Discussion}
\label{sec:discussion}
Our results show that VGGT can be unlocked as a sparse-view 3DGS
initializer with two targeted adaptations, and that the resulting
pipeline improves over InstantSplat at every view count on all
three datasets. The underlying problem, however, remains hard:
sparse-view 3DGS is fundamentally a per-scene optimization with no
learned cross-scene prior beyond the feed-forward geometry model
itself, and feed-forward predictors are known to suffer from
multi-view inconsistency and spatial drift under wide baselines,
low overlap, and out-of-domain
captures \cite{chen2026ggpt,liu2025vggt}. As a consequence, the
optimal near-plane and DLT acceptance thresholds are inherently
scene-dependent, and our fixed sparse-view preset is a reasonable
but not always optimal default; per-scene tuning of these knobs
would likely close the residual gap on the hardest scenes, at the
cost of the dataset-agnostic posture we adopt here.

Several failure modes affect both our pipeline and the
MASt3R-initialized baseline, and reflect classes of scenes that are
intrinsically difficult for sparse-view feed-forward geometry.
Largely textureless surfaces provide little photometric signal for
either the dense matcher or the subsequent 3DGS refinement; the
\textit{table} orbit in MVImgNet, with its broad smooth tabletop,
is representative. Reflective and specular materials introduce
view-dependent radiance that confuses the matcher and seeds
floating Gaussians, as seen on the \textit{car} and \textit{suv}
orbits. Thin elongated structures such as the rungs of
\textit{ladder} are difficult for dense depth predictors and tend
to produce diffuse Gaussians rather than crisp geometry.
Unbounded sky regions and dense foliage backgrounds, common in
\textit{bench} and \textit{bicycle}, encourage the matcher to
hallucinate correspondences in low-texture or quasi-periodic
areas, which surfaces as duplicate planes and ghosting in both
pipelines. These limitations are not unique to our adaptations;
they reflect what is achievable from a frozen geometry foundation
model on a handful of input views.

Three limitations are worth highlighting. First, our initialization is
heavier than InstantSplat: GGPT adds dense matching and a pretrained
point transformer on top of the VGGT forward pass, increasing both
initialization cost and the number of external models used by the
pipeline. Second, points without verified triangulation are initialized
from raw VGGT depth without an explicit multi-view consistency check.
These fallback points can account for a non-negligible fraction of the
initial cloud, especially in the $3$-view setting, and may introduce
artifacts when the feed-forward depth is locally inconsistent. Third,
LLFF remains challenging at $3$ views, where a few forward-facing
scenes such as \textit{horns}, \textit{room}, and \textit{trex}
dominate the average pose error, with both feed-forward
predictors breaking down under the narrow baselines.

These failure modes point to a broader limitation of current
sparse-view 3DGS pipelines: when the observed views provide insufficient
geometry, better filtering alone cannot recover missing structure. A
promising direction is therefore to incorporate learned generative
priors that can complete uncertain or weakly observed regions while
remaining constrained by the available views \cite{schmid2026genrecon}.
Such priors could complement geometry-based initialization by filling
in regions where sparse correspondences, feed-forward depth, and
photometric optimization are all under-constrained.

\section{Conclusions}
\label{sec:conclusions}
We introduced a pose-free sparse-view 3DGS pipeline that adapts
VGGT into a practical initializer for 3D Gaussian Splatting. The
method combines two targeted modifications: a scale-aware near
plane that makes the 3DGS rasterizer compatible with VGGT's
canonical coordinate frame, and an adaptation of GGPT into a
sparse-view 3DGS initializer through a recalibration of its DLT
acceptance thresholds and a raw-VGGT coverage fallback,
together preserving the dense initialization that 3DGS
optimization requires. Across T\&T, MVImgNet,
and LLFF, our pipeline consistently improves
over InstantSplat in rendering quality, with the largest gains
observed on MVImgNet and LLFF. The improvements are also
reflected in pose accuracy, especially on MVImgNet, where the
GGPT-refined VGGT initialization yields substantially lower
trajectory error across all view counts. These results suggest
that feed-forward 3D priors can be effective for sparse-view 3DGS
when their scale and cross-view consistency are made compatible
with the downstream rasterizer and optimizer. This makes the
approach relevant to rapid sparse-capture settings, such as
close-range object scanning and localized inspection from only a
few unposed views with limited overlap.

\bibliography{egbib}
\end{document}